\documentclass{article}

\PassOptionsToPackage{numbers,sort&compress,square}{natbib}

\usepackage[main, final]{neurips_2026}

\usepackage[utf8]{inputenc}
\usepackage[T1]{fontenc}
\usepackage{hyperref}
\usepackage{url}
\usepackage{booktabs}
\usepackage{amsfonts}
\usepackage{amsmath}
\usepackage{nicefrac}
\usepackage{microtype}
\usepackage{xcolor}
\newcommand{\rev}{\color{black}}
\newcommand{\projecturl}{{\urlstyle{same}\itshape\url{https://sreeharirajan.github.io/projects/ENACT/}}}

\usepackage{graphicx}
\usepackage{caption}

\title{ENACT: Single-Image Human-Scene Interaction Motion from Language via Foundation-Model Orchestration}

\author{%
  Sreehari Rajan$^{1}$ \quad Kunal Bhosikar$^{1}$ \quad Charu Sharma$^{1}$ \quad Nikos Athanasiou$^{2}$ \\
  $^{1}$Machine Learning Lab, IIIT Hyderabad \quad
  $^{2}$Max Planck Institute for Intelligent Systems, Germany
}

\begin{document}

\maketitle

\begin{figure}[h]
  \centering
  \includegraphics[width=\linewidth]{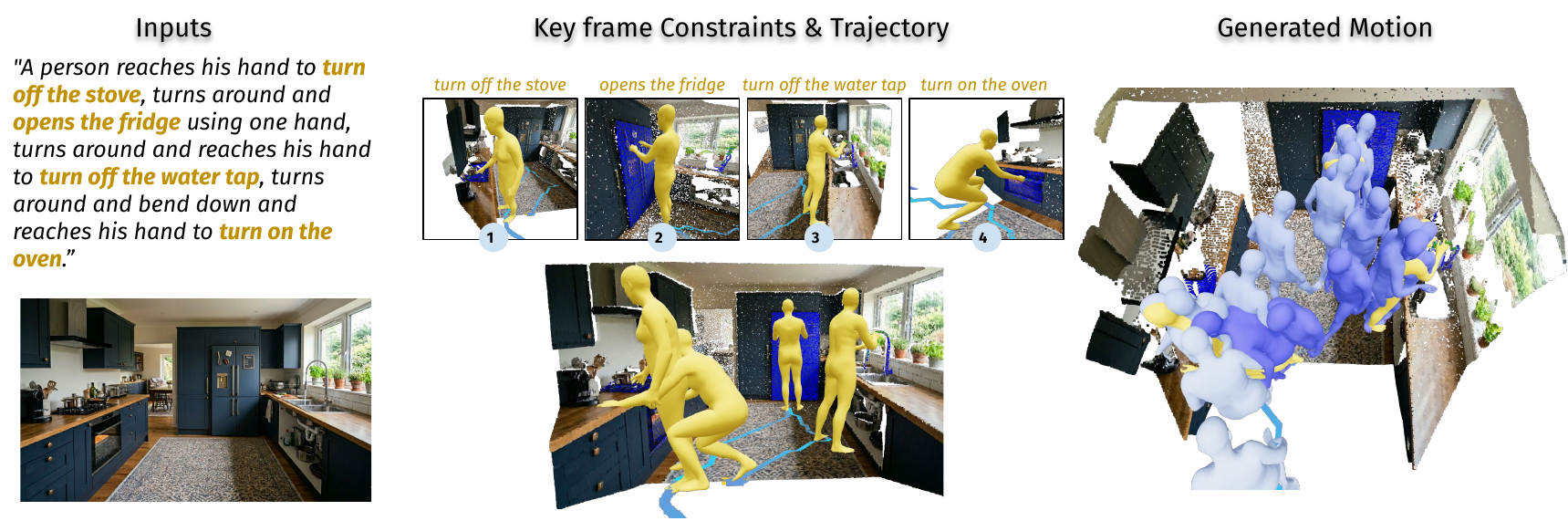}
  \caption{\textbf{ENACT} synthesizes scene-aware human-scene
  interaction motion from a single image and a free-form sentence.
  \emph{Left:} a casual kitchen image and a four-step instruction.
  \emph{Center:} the system parses the instruction into a sparse
  set of contact keyframes and resolves each keyframe to a
  contact-consistent pose on the reconstructed scene. \emph{Right:}
  a constraint-aware {\rev diffusion model} fills the motion between keyframes,
  producing one continuous sequence (walk to the stove, turn to the
  fridge, return to the tap, and bend to the oven). No stage is
  trained on HSI data.}
  \label{fig:teaser}
\end{figure}
\begin{abstract}
Given a single image of a room and a sentence such as ``a person
walks to the black armchair and sits down,'' producing a 3D motion
sequence of a virtual person performing the described action is out
of reach for existing methods. Scene-conditioned methods need hours
of paired (scene, motion, language) capture. Zero-shot methods need
a pre-scanned 3D scene. Image-based methods produce only static
poses. We propose a training-free pipeline that synthesizes
scene-aware human-scene interaction (HSI) motion from a single RGB
image and a free-form text prompt, with no HSI-specific training and
no pre-scanned 3D scene. The key observation is that every needed
capability already exists as a frozen foundation model: the
bottleneck is composition, not capability. Our method, ENACT, uses a
vision-language model (VLM) for high-level reasoning. The VLM parses
the input image and prompt into one structured keyframe per sentence,
listing the action verb, the body part, the target object, a six-bin
contact yaw, an image-edit prompt, and a foot-grounding flag. The
keyframe then drives {\rev seven} frozen specialists: a monocular 3D model for
the scene point cloud, an open-vocabulary segmenter for object
localization, a single-view mesh reconstructor for object geometry,
an instruction-following image editor for a synthetic interaction
image, an image-conditioned human-mesh recoverer for pose
initialization, a 2D-grounded 3D contact predictor for object
affordance{\rev , and a constraint-conditioned motion diffusion model for
motion synthesis}. Per-keyframe contact poses are optimized under a
whole-body diffusion prior, and {\rev the} motion
{\rev diffusion model} connects successive keyframes into one continuous motion.
ENACT achieves the lowest mean and maximum scene penetration and the
lowest foot sliding among all baselines on a standard HSI benchmark,
despite consuming the smallest input. ENACT also generalizes to
{\rev a synthetic dataset} and to in-the-wild phone images, including
chained multi-step interactions. {\rev Code
will be released at~\projecturl.}

\end{abstract}

\section{Introduction}
\label{sec:intro}

Producing realistic human motion inside real-world 3D environments is
a key requirement for embodied AI applications, including household
robotics, character animation, and immersive AR\@. State-of-the-art
human-scene interaction (HSI) methods address this requirement by
training scene-conditioned motion generators on paired data inside
scanned 3D environments. The remaining bottleneck for scaling HSI to
real applications is no longer motion synthesis itself, but the cost
of acquiring matched 3D scenes for every environment in which the
synthesized humans should act. Our goal is to lift that bottleneck:
given a single RGB image of an indoor scene and a free-form text
instruction, we synthesize a 3D motion sequence of a person
performing the described action inside the depicted scene. As a
running example, Fig.~\ref{fig:teaser} shows a casual kitchen image
together with {\rev an instruction to turn off the stove, open the
fridge, turn off the water tap, and turn on the oven.}
The desired output is a 3D motion sequence in which a virtual person
performs exactly that action, with feet on the floor, no walking
through the counter, and the right body part in contact with the
right appliance at each stop.

The image-and-text input modality fits how interaction tasks are
described in practice. Casual images of indoor environments already
exist by the billion, and capturing an additional image requires no
specialized hardware. Text instructions are a natural medium for
describing what a person should do in a scene, and at deployment a
text instruction is already the form in which the request arrives,
e.g., from a household robot's voice interface or from an animator's
prompt box. The combination of an image and a text instruction
therefore avoids motion capture and 3D scanning, and matches the
deployment interface of many downstream applications.

No prior approach covers this combination of inputs.
Scene-conditioned methods~\cite{wang2022humanise, jiang2024scaling,
jiang2024autonomous, yi2024tesmo, hwang2025scenemi} train on paired
data inside scanned 3D environments, and accept neither casual
images nor full instruction freedom. Zero-shot methods relax
training, but retain the 3D scan:
GenZI~\cite{li2024genzi} and ZeroHSI~\cite{li2024zerohsi} both consume
pre-built 3D geometry. Image-based methods focus on static pose
reconstruction rather than motion synthesis.
PhySIC~\cite{physic2025} recovers a contact-consistent body from one
frame, and InHabit~\cite{kister2026inhabit} populates known 3D scenes
using foundation-model image priors. Neither PhySIC nor InHabit
produces animated motion.

We formulate scene-aware HSI motion as a decomposition of the task
into three stages: high-level reasoning, geometric grounding, and
motion synthesis. In the first stage, a vision-language model (VLM)
reasons jointly about the image and the text and produces a
structured plan that describes what the person should do in the
scene. In the second stage, the plan is grounded in 3D geometry
through a per-keyframe optimization that yields an SMPL-X contact
pose at the moment of contact with each target object. In the third
stage, a constraint-conditioned motion {\rev diffusion model} fills the frames
between successive contact poses into one continuous SMPL-X motion
sequence. Every component along the three stages is a pre-trained
foundation model; no model is trained for the HSI task.

The three stages are realized by one VLM and seven frozen specialist
models. The VLM (Qwen3-VL~\cite{qwen3vl}) parses the image and the
text into one structured keyframe per sentence
(Eq.~\ref{eq:keyframe} in Sec.~\ref{sec:method_vlm}). Each keyframe
is then resolved by six perception specialists: a monocular 3D model
(MoGe~\cite{wang2025moge}{\rev, with metric scale from
MoGe-2~\cite{wang2025moge2}}) recovers the metric scene point cloud; an
open-vocabulary segmenter (Grounded-SAM~\cite{ren2024grounded,
liu2023grounding, kirillov2023segany}) localizes the target object
and the floor in the input image; a single-view mesh reconstructor
(SAM~3D~\cite{sam3dteam2025sam3d3dfyimages}) recovers complete
object geometry; an instruction-following image editor
(FLUX-Kontext~\cite{labs2025flux1kontextflowmatching}) inserts a
synthetic person performing the described interaction into the input
image; an image-conditioned human-mesh recoverer
(GVHMR~\cite{shen2024gvhmr}) initializes the body pose from the
edited image; and a 2D-grounded 3D contact predictor
(InteractVLM~\cite{dwivedi_interactvlm_2025}) emits the per-vertex
object affordance. A per-keyframe optimizer with a whole-body pose
prior~\cite{lu2025dposerx} combines these signals into the final
contact-frame body. A constraint-conditioned motion {\rev diffusion model}
(Kimodo~\cite{Kimodo2026}), the seventh specialist, connects
successive keyframes into one SMPL-X motion sequence. {\rev MoGe-2
supplies the metric scale and DPoser-X the pose prior.} ENACT
(Fig.~\ref{fig:arch}) is the resulting framework.

On the AnyInteraction benchmark~\cite{li2024zerohsi}, ENACT achieves
the lowest mean and maximum scene penetration and the lowest foot
sliding among all baselines, despite operating on the smallest input.
Per-stage ablations isolate affordance snapping as the
dominant contributor to penetration reduction. The image-conditioned
pose initializer and the whole-body pose prior together drive most
of the foot-sliding improvement. ENACT generalizes qualitatively to
synthetic scenes from TRUMANS~\cite{jiang2024scaling} and to
in-the-wild phone images.

\noindent\textbf{Contributions.}\
(i)~The first method, to the best of our knowledge, that synthesizes
scene-aware HSI motion from a single in-the-wild RGB image and a
free-form language instruction, with no HSI-specific training and no
pre-scanned 3D scene.
(ii)~A reformulation of HSI synthesis from a training problem into a
three-stage decomposition (high-level VLM reasoning, geometric
grounding into per-keyframe contact poses, and constraint-conditioned
motion synthesis), realized by orchestrating one VLM and seven
independently trained frozen foundation models.
(iii)~Quantitative evidence on AnyInteraction that this
training-free decomposition matches or beats baselines consuming
full 3D scenes {\rev (lower penetration depth and foot sliding)}, per-stage ablations of the contact-driven
optimizer, and qualitative generalization to synthetic scenes and
in-the-wild images.

\section{Related Work}
\label{sec:related}

\noindent\textbf{Scene-aware human motion synthesis.}\
State-of-the-art HSI methods train scene-conditioned policies on
paired (scene, motion, language) data. HUMANISE~\cite{wang2022humanise}
introduces the setup on AMASS-aligned ScanNet.
Move-as-You-Say~\cite{wang2024affordmotion} factors the problem
through trained affordance prediction.
TRUMANS~\cite{jiang2024scaling} captures 15 hours of motion across
100 scenes and trains an autoregressive diffusion model conditioned
on local scene occupancy. LINGO~\cite{jiang2024autonomous} extends
TRUMANS to free-form text using an autonomous scheduler that segments
motion into locomotion, reach, and interaction stages. The LINGO
scheduler serves as a learned analogue of the structured per-keyframe
output that ENACT obtains from the VLM.
TeSMo~\cite{yi2024tesmo} pre-trains a goal-reaching text-to-motion
model and fine-tunes a scene-aware variant.
SceneMI~\cite{hwang2025scenemi} performs sparse-keyframe in-betweening
on voxelized scene occupancy. MOGRAS~\cite{bhosikar2025mogras} adds
an HSI dataset and model focused on grasping.
{\rev HOSIG~\cite{yao2026hosig} and InfBaGel~\cite{zou2026infbagel}
extend scene-aware synthesis to human-object-scene interaction, in
which the human picks up and moves an object through voxelized scene
occupancy.} All of the methods
above consume a pre-scanned 3D scene and depend on hours of paired
training data.
{\rev SceneMI, HOSIG, and InfBaGel additionally require explicit
keyframes, objects, or trajectories as input, and HOSIG and InfBaGel
target dynamic object manipulation; ENACT instead addresses
static-contact interaction and is training-free from a single RGB
image.}

\noindent\textbf{Zero-shot human-scene interaction.}\
Recent methods remove the training requirement, but retain the 3D
scan. GenZI~\cite{li2024genzi} uses VLM-based inpainting to insert
2D humans into rendered scene views and lifts the inpainted humans to
3D SMPL-X, but produces only static poses.
ZeroHSI~\cite{li2024zerohsi} animates a pre-built Gaussian-splat
scene through video diffusion.
InterDreamer~\cite{xu2024interdreamer},
HOI-PAGE~\cite{li2026hoipage}, and
InteractAnything~\cite{zhang2025interactanything} synthesize
text-to-HOI on isolated objects without scene context.
InteracTalker~\cite{rajan2025interactalker} couples HOI synthesis
with co-speech gesture from text. ENACT shares the orchestration
spirit of these methods. To the best of our knowledge, ENACT is the
first method that takes a single RGB image of an unconstrained real
scene as the only geometric input and emits a full motion sequence.

\noindent\textbf{Single-image human-scene perception.}\
A complementary line recovers humans inside scenes from a single
image, but does not produce motion. PhySIC~\cite{physic2025}
reconstructs a metric SMPL-X mesh, a dense surface, and a per-vertex
contact map from one frame. SHARE~\cite{share2025} aligns SMPL meshes
to a monocular point map. POSA~\cite{hassan2021posa} predicts
per-vertex contact features on SMPL-X for static placement.
InHabit~\cite{kister2026inhabit} populates known 3D scenes with
context-appropriate humans through a render-generate-lift loop, and
builds a static-pose dataset. ENACT extends this single-image
paradigm to motion synthesis, with no known 3D scene and a free-form
text instruction.

\noindent\textbf{Foundation-model orchestration for embodied tasks.}\
Orchestrating frozen foundation models around a structured language
interface is established in robotics.
Code-as-Policies~\cite{liang2023codeaspolicies} has an LLM emit
executable Python over perception and control APIs.
VoxPoser~\cite{huang2023voxposer} composes 3D value maps from
LLM-generated code. ReKep~\cite{huang2024rekep} solves sparse
VLM-authored keypoint constraints with a downstream optimizer, and
is methodologically the closest precedent to ENACT's per-keyframe
output. To the best of our knowledge, this paradigm has not been
transferred to full-body HSI motion synthesis from in-the-wild
images.

\noindent\textbf{Constraint-conditioned motion diffusion.}\
ENACT treats keyframes and trajectories as inference-time constraints
on a frozen motion diffusion prior, building on
MDM~\cite{tevet2023mdm}, GMD~\cite{karunratanakul2023gmd},
OmniControl~\cite{xie2024omnicontrol}, CondMDI~\cite{cohan2024condmdi},
and PriorMDM~\cite{shafir2024priormdm}. Kimodo~\cite{Kimodo2026}
unifies full-body keyframes, end-effector positions, 2D paths, and
foot contacts in one constraint vocabulary. ENACT consumes Kimodo as
a frozen module, and modifies none of the diffusion models above.

\section{Method}
\label{sec:method}

\begin{figure}[!t]
  \centering
  \includegraphics[width=0.95\linewidth]{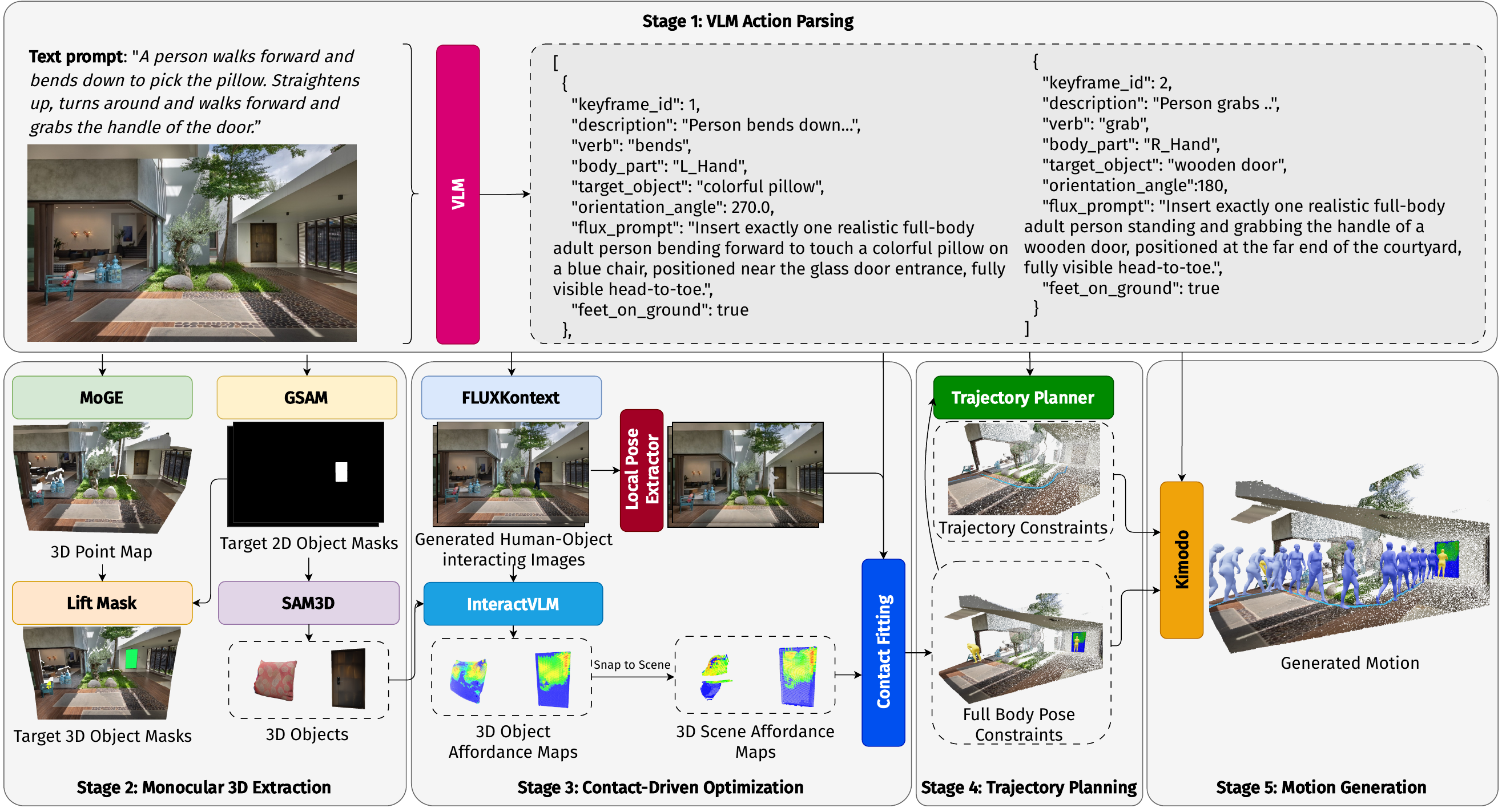}
  \caption{\textbf{ENACT pipeline.} A VLM~\cite{qwen3vl} parses the
  input image and prompt into one keyframe per sentence
  (Eq.~\ref{eq:keyframe}). Three image-only models recover the scene
  representation: MoGe~\cite{wang2025moge}{\rev, with metric scale from
  MoGe-2~\cite{wang2025moge2},} produces a metric scene
  point cloud, Grounded-SAM~\cite{ren2024grounded, liu2023grounding,
  kirillov2023segany} produces per-object 2D masks, and
  SAM~3D~\cite{sam3dteam2025sam3d3dfyimages} reconstructs complete
  object meshes.
  FLUX-Kontext~\cite{labs2025flux1kontextflowmatching} edits a person
  into the image. GVHMR~\cite{shen2024gvhmr} returns an SMPL-X pose
  initialization, and InteractVLM~\cite{dwivedi_interactvlm_2025}
  emits the \emph{object} affordance map. The matching \emph{human}
  contact mask is supplied by the VLM, via the body-part field of the
  keyframe. Affordance snapping transfers the SAM~3D affordance onto
  the measured MoGe surface, and contact-fit optimizes an SMPL-X body
  under a DPoser-X~\cite{lu2025dposerx} prior.
  Kimodo~\cite{Kimodo2026} infills the motion in phases: walking
  conditioned on the planner's trajectory, interaction conditioned on
  the optimized end pose, and (between consecutive keyframes)
  transitions conditioned on the two adjacent poses.}
  \label{fig:arch}
\end{figure}

\noindent\textbf{Overview and notation.}\label{sec:method_overview}\
ENACT takes an image $I \in \mathbb{R}^{H \times W \times 3}$ and a
prompt $t = s_1\dots s_K$ ($K$ sentences), and returns an SMPL-X
motion sequence $M = {(\theta_t, \psi_t, \tau_t)}_{t=1}^{T}$ in a
metric world frame with floor at $y=0$ and $+y$ up. SMPL-X parameters
are $(\beta, \theta, \psi, \tau)$ for shape, global orientation, body
pose, and translation. The fitted floor plane is
$\mathbf{n}^\top \mathbf{p} + d = 0$. Five stages run in pipeline
order (Fig.~\ref{fig:arch}): action parsing, scene understanding,
contact-driven pose optimization, trajectory planning, and phased
motion generation. All learned components are frozen pre-trained
models. The VLM is Qwen3-VL-8B-Instruct~\cite{qwen3vl}.

\noindent\textbf{VLM action parsing.}\label{sec:method_vlm}\
A single Qwen3-VL-8B-Instruct call consumes $(I, t)$ and emits exactly
$K$ keyframes:
\begin{equation}
\label{eq:keyframe}
k_i = \big(\,\text{verb}_i,\, \text{body}_i,\, \text{target}_i,\,
\theta^{i}_{\text{yaw}},\, p^{i}_{\text{flux}},\,
b^{i}_{\text{feet}}\,\big),
\end{equation}
where $\theta^{i}_{\text{yaw}}$ is mapped from a six-bin facing label
(forward, forward-left, forward-right, left, right, backward) via a
fixed lookup, $p^{i}_{\text{flux}}$ is a FLUX-Kontext edit prompt,
and $b^{i}_{\text{feet}} \in \{0,1\}$ gates the foot-grounding
losses. The VLM authors only \emph{interaction} keyframes, not
locomotion keyframes; locomotion is delegated to {\rev the trajectory
planner}, which avoids hallucinated waypoints and
grounds collision-free planning in measured geometry.

\noindent\textbf{Scene understanding.}\label{sec:method_scene}\
\emph{Dense depth and metric scale.}\
MoGe v1~\cite{wang2025moge} produces a per-pixel point map $P$,
camera intrinsics $K$, and an edge-validity mask
$\mathcal{M}_{\text{edge}}$, with geometry accurate up to an unknown
global scale. {\rev Surface normals are estimated from the point
cloud.} MoGe-2{\rev~\cite{wang2025moge2}}, run on the same image at the same resolution,
emits a metric-scale point map. The two clouds are pixel-aligned, so
ENACT recovers the scale factor as the robust median ratio
$s = \mathrm{median}(z_{v2}/z_{v1})$, where $z_{v1}$ and $z_{v2}$ are
the per-pixel depth values of MoGe v1 and MoGe-2. The MoGe v1 cloud
is then multiplied by $s$ to put all subsequent geometry in
meters.
The MoGe v1 cloud (rescaled by
$s$) is the pipeline's geometric backbone, since SAM~3D's object
reconstruction is anchored to the v1 frame; MoGe-2 contributes only
the scalar $s$.\\
\emph{Object and floor grounding.}\
Grounded-SAM~\cite{ren2024grounded, liu2023grounding,
kirillov2023segany} runs once per target and once with the prompt
``floor''. Each 2D mask is intersected with $\mathcal{M}_{\text{edge}}$
and lifted through $P$, yielding per-object clouds
$P^{\text{obj}}_{\text{moge}}$ and a floor cloud
$P^{\text{floor}}_{\text{moge}}$.\\
\emph{Complete object geometry.}\label{sec:method_sam3d}\
The lifted object cloud is visible-front only, so ENACT obtains
complete geometry from SAM~3D~\cite{sam3dteam2025sam3d3dfyimages}.
SAM~3D's output is metric-scale ambiguous; ENACT aligns the SAM~3D
mesh to the MoGe scene by rendering through MoGe's intrinsics and
matching the visible silhouette against $P^{\text{obj}}_{\text{moge}}$,
fitting a height-ratio scale and a centroid translation. The aligned
mesh is consumed by InteractVLM and by affordance snapping.\\
\emph{Floor plane and walkable region.}\
RANSAC fits a plane $(\mathbf{n}, d)$ to
$P^{\text{floor}}_{\text{moge}}$.
{\rev The walkable region $W$ is extracted by treating scene points
$0.1$--$0.6$\,m above the fitted plane as obstacles, voxelizing the
floor (voxel size $r_{\text{buf}}/16$), and pruning any cell within
the obstacle buffer radius $r_{\text{buf}}=0.4$\,m of an obstacle.
The height band excludes ceilings and door tops while still treating
low furniture as obstacles.}
$W$ is shared by the foot-walkable loss
and the trajectory planner.
{\rev The $r_{\text{buf}}$ pruning acts as a whole-body clearance margin: the
planner routes only through cells that leave room for the full body,
not just for the root point.}\\
\emph{Scene-to-world alignment.}\
Kimodo expects floor at $y=0$, $+y$ up, walk direction $+z$. ENACT
applies a rigid transform $T_{s\to w}$: gravity-align so that
$\mathbf{n} \to +\hat{\mathbf{y}}$, translate so that the floor
passes through the origin, and yaw-rotate so that camera-forward
projects onto $+z$. $T_{s\to w}$ is applied to the scene cloud, the
walkable region, the per-object points, and the floor plane before
contact fitting. Floor penetration {\rev (Eq.~\ref{eq:floorpen},
Appendix~\ref{app:loss_pen})} is then a signed distance against $y=0$.

\noindent\textbf{Synthetic interaction image (FLUX-Kontext).}\label{sec:method_flux}\
FLUX.1-Kontext-dev~\cite{labs2025flux1kontextflowmatching} edits $I$
with $p^{i}_{\text{flux}}$, inserting a full-body person performing
the interaction without altering the scene (an invariant enforced by
the prompt template). The edited image $\tilde{I}_i$ feeds both
InteractVLM and GVHMR.

\noindent\textbf{Affordance and contact maps.}\label{sec:method_intvlm}\
InteractVLM~\cite{dwivedi_interactvlm_2025} consumes $\tilde{I}_i$
and the canonical SAM~3D mesh, and emits an object affordance score
$a_o \in {[0,1]}^{|V_{\text{sam3d}}|}$. The matching human-side
contact mask is supplied by the VLM via the $\text{body}_i$ field of
the keyframe, which selects a static SMPL-X body-segment template.
We adopt the static template rather than InteractVLM's per-vertex
human-contact score $a_h$, because $a_h$ is conditioned on the
FLUX-edited image and varies across runs.

\noindent\textbf{Affordance snapping.}\label{sec:method_snap}\
The affordance $a_o$ lives on the hallucinated SAM~3D mesh, but
contact fitting must operate on the measured MoGe object cloud,
which is incomplete but real and metric. ENACT bridges the two with
a nearest-neighbor transfer:
\begin{equation}
\tilde{a}_o(p) = a_o\!\big(\,\arg\min_{v \in V_{\text{sam3d}}}
\|p - v\|\,\big), \qquad p \in P^{\text{obj}}_{\text{moge}}.
\label{eq:snap}
\end{equation}
Affordance reasoning thus happens on the hallucinated mesh, while
the optimizer pulls the body only toward the surface that the camera
actually saw. Using SAM~3D vertices as the contact target directly
(an ablation in Sec.~\ref{sec:exp}) loses MoGe's geometric fidelity,
and the resulting alignment errors manifest as scene penetration.

\noindent\textbf{Local pose initialization (GVHMR).}\label{sec:method_gvhmr}\
GVHMR~\cite{shen2024gvhmr} runs on $\tilde{I}_i$ and emits an initial
body pose and a global orientation. ENACT replaces GVHMR's global
yaw with the keyframe's scene-aligned $\theta^{i}_{\text{yaw}}$ and
keeps GVHMR's pitch and roll, preserving image-recovered body lean
while the keyframe sets the facing direction. The root is placed
along the camera-to-object direction with a small margin and dropped
onto the floor plane, avoiding deep penetrations at iteration zero.

\noindent\textbf{Constrained pose optimization.}\label{sec:method_contact_opt}\
ENACT optimizes $(\theta, \psi, \tau)$ via Adam ($\mathrm{lr}=10^{-3}$)
for up to $1000$ iterations, stopping early when the total-loss
change drops below $10^{-6}$; $\beta$ is fixed to the mean shape. The
total loss is $\mathcal{L} = \sum_{k} \lambda_k \mathcal{L}_k$, and
combines eight terms: a bidirectional Chamfer contact loss between
the snapped contact points $\{p : \tilde{a}_o(p) \ge \tau_a\}${\rev, with
contact threshold $\tau_a{=}0.5$,} and
the human contact vertices $V_h$ ($\lambda{=}1.0$); object and scene
penetration losses ($0.8$ and $1.0$, signed by SAM~3D and PCA normals
respectively); a floor penetration loss ($1.0$); two foot terms gated
by $b^{i}_{\text{feet}}{=}1$ for foot grounding ($1.0$) and
foot-walkable pull ($0.5$); a pitch/roll tilt regularizer to GVHMR
($2.0$); and the DPoser-X prior~\cite{lu2025dposerx} ($0.1$).
Per-term equations are in Appendix~\ref{app:losses}. The optimizer
returns $(\theta_i^{*}, \psi_i^{*}, \tau_i^{*})$, used downstream as
the interaction-frame full-body constraint.
{\rev This stage also absorbs inconsistencies between the upstream
modules. Predicted contacts are first snapped to the measured MoGe
cloud (Eq.~\ref{eq:snap}), and the body is then fitted to them under
the DPoser-X prior, so errors in the GVHMR pose, the FLUX-Kontext image
it was estimated from, and the InteractVLM contacts are corrected
against the observed geometry rather than used directly. Segmentation
only selects which object the contacts belong to, and small mask
errors are tolerated because contacts are pulled onto the measured
cloud. A per-module stress test is reported in
Appendix~\ref{app:reb_sensitivity}.}

\noindent\textbf{Obstacle-aware trajectory planning.}\label{sec:method_traj}\
Per interaction keyframe, the planner returns a 2D walk path on the
floor plane that ends at the contact-fitted root XZ
$(\tau_i^{*})_{xz}$. The start point is the camera-projected ground
point for the first keyframe and the previous keyframe's root XZ for
subsequent keyframes. $W$ is rasterized at $5$\,cm, and A* on the
rasterized grid returns a polyline; if the start lands outside $W$,
the planner walks straight until the path enters $W$. A Catmull-Rom
spline (tension $0.5$) smooths the polyline and is sampled at
$30$\,fps. The default walk speed is $0.5$\,m/s, capped so that no
single Kimodo conditioning prompt spans $\ge\!10$\,s of motion (each
walk is therefore at most $9$\,s). The interaction phase is
allocated $60$ frames ($2$\,s at $30$\,fps). The planner outputs a
2D root trajectory for the walk and a single full-body keyframe at
the contact frame.

\noindent\textbf{Phased motion generation.}\label{sec:method_motion}\
Motion infilling is delegated to Kimodo~\cite{Kimodo2026}, a
diffusion-based motion-infill model that takes a text prompt and
sparse spatiotemporal constraints and emits dense SMPL-X motion.
Conditioning Kimodo on \emph{both} the trajectory and the contact
pose simultaneously biases early walk frames toward the target
configuration (Fig.~\ref{fig:qualitative_single_stage_kimodo}); ENACT
therefore issues one Kimodo call per phase. Text prompts come from
the user's input (not from the VLM): each sentence is split on
\mbox{``\texttt{ and }''} into per-phase chunks, mapped to walk and
interaction for the first sentence and to transition, walk, and
interaction for subsequent ones, with each chunk prefixed by ``A
person''. The three phase types are:
\emph{Walk:} the smoothed 2D root waypoints from {\rev the trajectory
planner} plus the walk chunk.
\emph{Interaction:} two pinned full-body keyframes (last Walk frame
and the contact-fitted pose
$(\theta_i^{*}, \psi_i^{*}, \tau_i^{*})$) plus the interaction chunk.
\emph{Transition} (when $K{>}1$): two pinned poses (prior interaction's
final frame and next Walk's frame~0) plus the transition chunk;
Kimodo generates the stand-up, turn-around, or re-approach motion.
Each phase is normalized into Kimodo's canonical frame (origin, feet
on floor, $+z$) and inverse-transformed back. Kimodo runs $D{=}100$
diffusion steps per call. The result is a single SMPL-X motion
sequence $M$ ready for evaluation in \S\ref{sec:exp}.

\section{Experiments}
\label{sec:exp}

\begin{table}[!t]
  \centering
  \caption{\textbf{Quantitative evaluation on
  AnyInteraction~\cite{li2024zerohsi}} ($n{=}13$). ENACT achieves the
  lowest $Pene_{mean}$, $Pene_{max}$, and $FS$ from a single RGB
  image. Higher $Pene_{\%scene}$ {\rev partly reflects distance-function
  asymmetry (see Appendix~\ref{app:reb_gt_penetration} for GT-mesh
  evaluation). ENACT (approx.) uses the point-cloud approximation;
  ENACT (exact, SAM~3D) follows the ZeroHSI protocol against the
  scene-aligned SAM~3D target mesh only, rather than the whole scene.
  Bold: best under the exact protocol.}}
  \label{tab:quantitative_anyinteraction}
  \footnotesize
  \setlength{\tabcolsep}{4pt}
  \begin{tabular}{llcccc}
    \toprule
    Method & Input & $Pene_{\%scene}\!\downarrow$ & $Pene_{mean}\!\downarrow$ & $Pene_{max}\!\downarrow$ & $FS\!\downarrow$ \\
    \midrule
    TRUMANS~\cite{jiang2024scaling}  & 3D scene + goal + label    & $0.046$         & $0.240$         & $1.892$         & $0.196$ \\
    LINGO~\cite{jiang2024autonomous} & 3D scene + goal + text     & $0.058$         & $0.421$         & $2.056$         & $0.106$ \\
    ZeroHSI~\cite{li2024zerohsi}     & 3D Gaussian + state + text & $\mathbf{0.019}$ & $0.147$         & $1.330$         & $0.158$ \\
    ENACT {\rev (approx.)}             & 2D image + text            & $1.880$         & {\rev $0.030$}  & {\rev $0.085$}  & $\mathbf{0.058}$ \\
    {\rev ENACT (exact, SAM~3D)}       & {\rev 2D image + text}     & {\rev $0.129$}  & {\rev $\mathbf{0.070}$} & {\rev $\mathbf{0.441}$} & {\rev $\mathbf{0.058}$} \\
    \bottomrule
  \end{tabular}
\end{table}

\begin{table}[!t]
  \centering
  \caption{\textbf{Ablation} ($n{=}4$, 2 indoor + 2 outdoor).
  Affordance snapping has the largest single effect on penetration;
  GVHMR and DPoser-X dominate $FS$ and motion realism. {\rev Penetration
  uses the point-cloud approximation of Sec.~\ref{sec:exp_metrics} for
  all variants.}}
  \label{tab:quantitative_ablation}
  \small
  \begin{tabular}{lllll}
    \toprule
    Method & $Pene_{\%scene}\!\downarrow$ & $Pene_{mean}\!\downarrow$ & $Pene_{max}\!\downarrow$ & $FS\!\downarrow$ \\
    \midrule
    \emph{w/o} GVHMR initializer   & $2.389$         & $0.022$         & $0.083$         & $0.082$ \\
    \emph{w/o} DPoser-X prior      & $\mathbf{1.721}$ & $0.020$         & $0.087$         & $0.092$ \\
    \emph{w/o} affordance snapping & $3.901$         & $0.034$         & $0.093$         & $0.081$ \\
    Full                           & $1.861$         & $\mathbf{0.017}$ & $\mathbf{0.075}$ & $\mathbf{0.051}$ \\
    \bottomrule
  \end{tabular}
\end{table}

\begin{figure}[!t]
  \centering
  \includegraphics[width=0.9\linewidth]{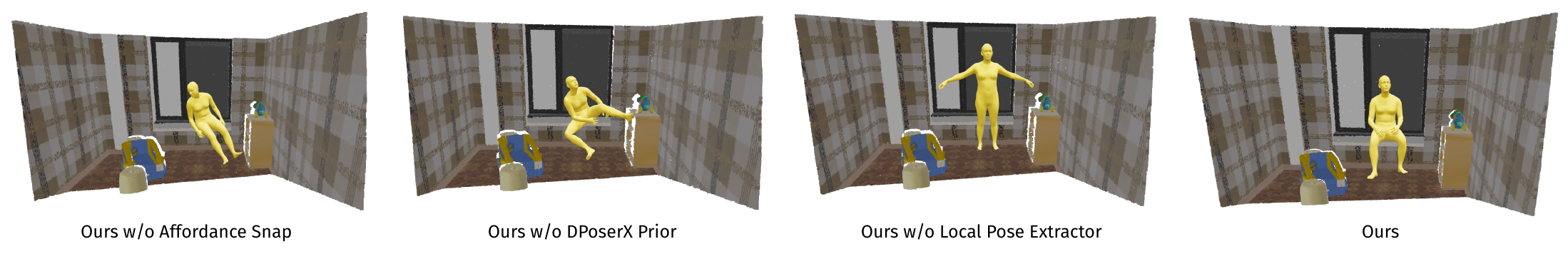}
  \caption{\textbf{Qualitative ablation.} Without affordance snapping,
  the body is pulled toward the SAM~3D mesh instead of the measured
  surface, increasing penetration. Removing GVHMR or DPoser-X reduces
  motion realism.}
  \label{fig:qualitative_ablation}
\end{figure}

\begin{figure}[!t]
  \centering
  \includegraphics[width=0.9\linewidth]{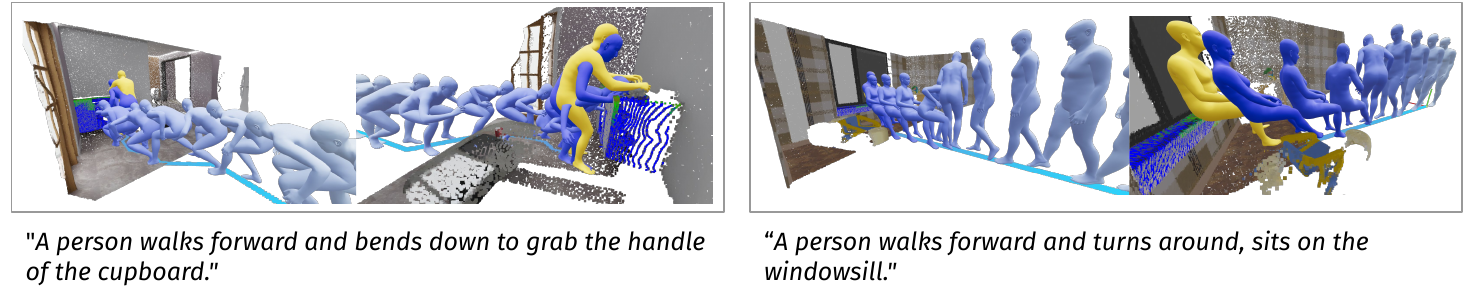}
  \caption{\textbf{Single-stage Kimodo corrupts the walk}, motivating
  the per-phase split {\rev (Phased motion generation,
  Sec.~\ref{sec:method_motion})}. Joint conditioning
  on trajectory and target pose causes premature body adaptation
  during walking.}
  \label{fig:qualitative_single_stage_kimodo}
\end{figure}

\noindent\textbf{Datasets and prompts.}\label{sec:exp_data}\
Quantitative evaluation is on the AnyInteraction
benchmark~\cite{li2024zerohsi}. ENACT targets static scenes, so
sequences with moving target objects are excluded. The remaining
subset contains 10 scenes and 13 sequences spanning the categories
bar, bedroom~$\times 3$, bicycle, cafe, greenhouse, gym,
living\_room~$\times 2$, playground, store, and truck. Each prompt
sentence becomes one keyframe of Eq.~\ref{eq:keyframe}.
Generalization is shown qualitatively on TRUMANS
scenes~\cite{jiang2024scaling} and on in-the-wild phone images.

\noindent\textbf{Baselines.}\label{sec:exp_baselines}\
ENACT is compared against three scene-aware HSI methods.
TRUMANS~\cite{jiang2024scaling} is supervised and consumes a 3D
scene mesh, a goal location, and an action label.
LINGO~\cite{jiang2024autonomous} is supervised and consumes a 3D
scene, a goal position, and a text prompt.
ZeroHSI~\cite{li2024zerohsi} is training-free and consumes a 3D
Gaussian scene, an initial human state, and a text prompt. ENACT
alone consumes a single RGB image and free-form text.
Baseline numbers in
Table~\ref{tab:quantitative_anyinteraction} are taken from the
ZeroHSI paper~\cite{li2024zerohsi}, which evaluates all three under
a shared protocol on AnyInteraction{\rev, mapping each text prompt to
the baseline's expected interface (goal locations for TRUMANS, goal
positions for LINGO, and initial states plus text for ZeroHSI)}. The ZeroHSI protocol scores
penetration as a signed-distance query against the ground-truth
scene SDF, available because AnyInteraction ships with ground-truth
geometry; ENACT, by construction, has no access to that geometry and
scores penetration against its own MoGe cloud via the KD-tree query
defined below. The two distance functions are not directly comparable
on $Pene_{\%scene}$, and we discuss the resulting asymmetry {\rev in
the quantitative comparison}.

\begin{figure}[!t]
  \centering
  \includegraphics[width=0.72\linewidth]{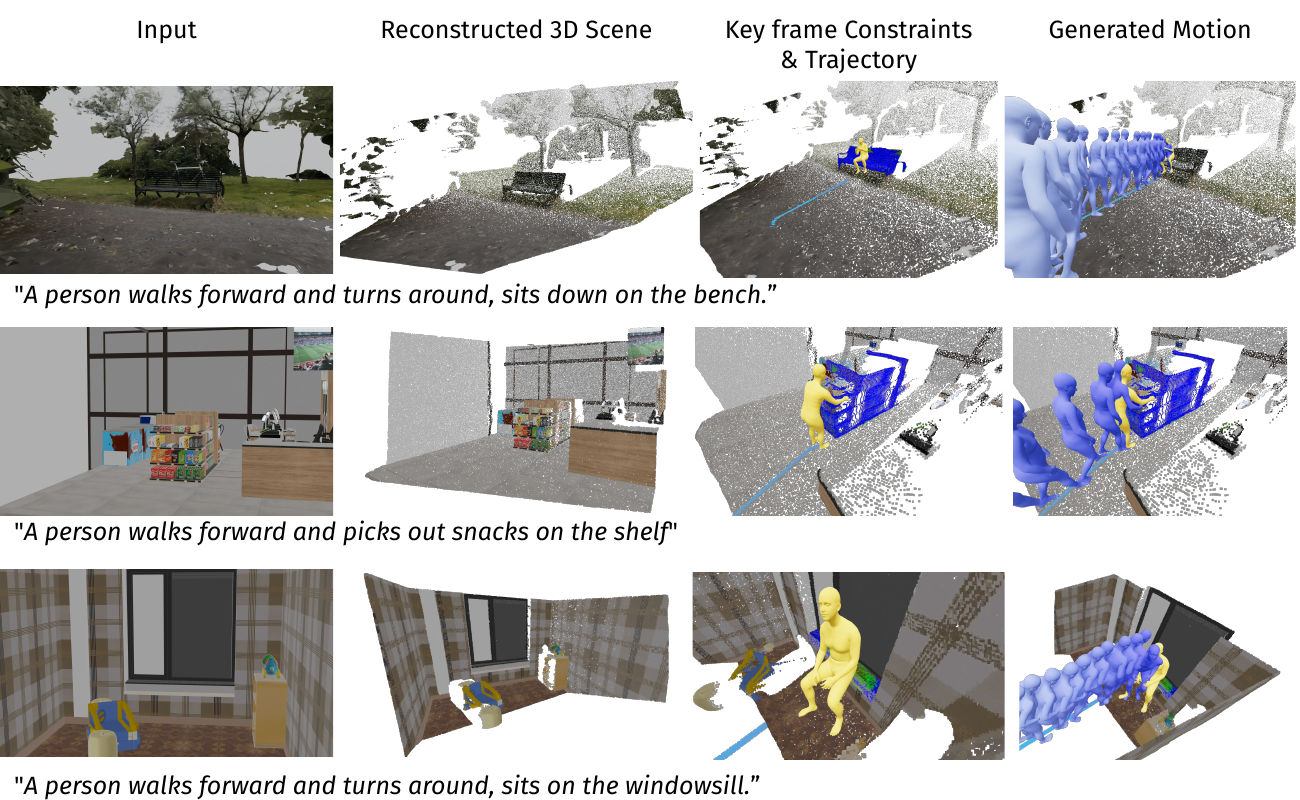}
  \caption{\textbf{Qualitative results on
  AnyInteraction~\cite{li2024zerohsi}.} ENACT produces
  contact-consistent interactions with smooth locomotion and accurate
  object contact from a single RGB image.}
  \label{fig:qualitative_anyinteraction}
\end{figure}

\begin{figure}[!t]
  \centering
  \includegraphics[width=0.77\linewidth]{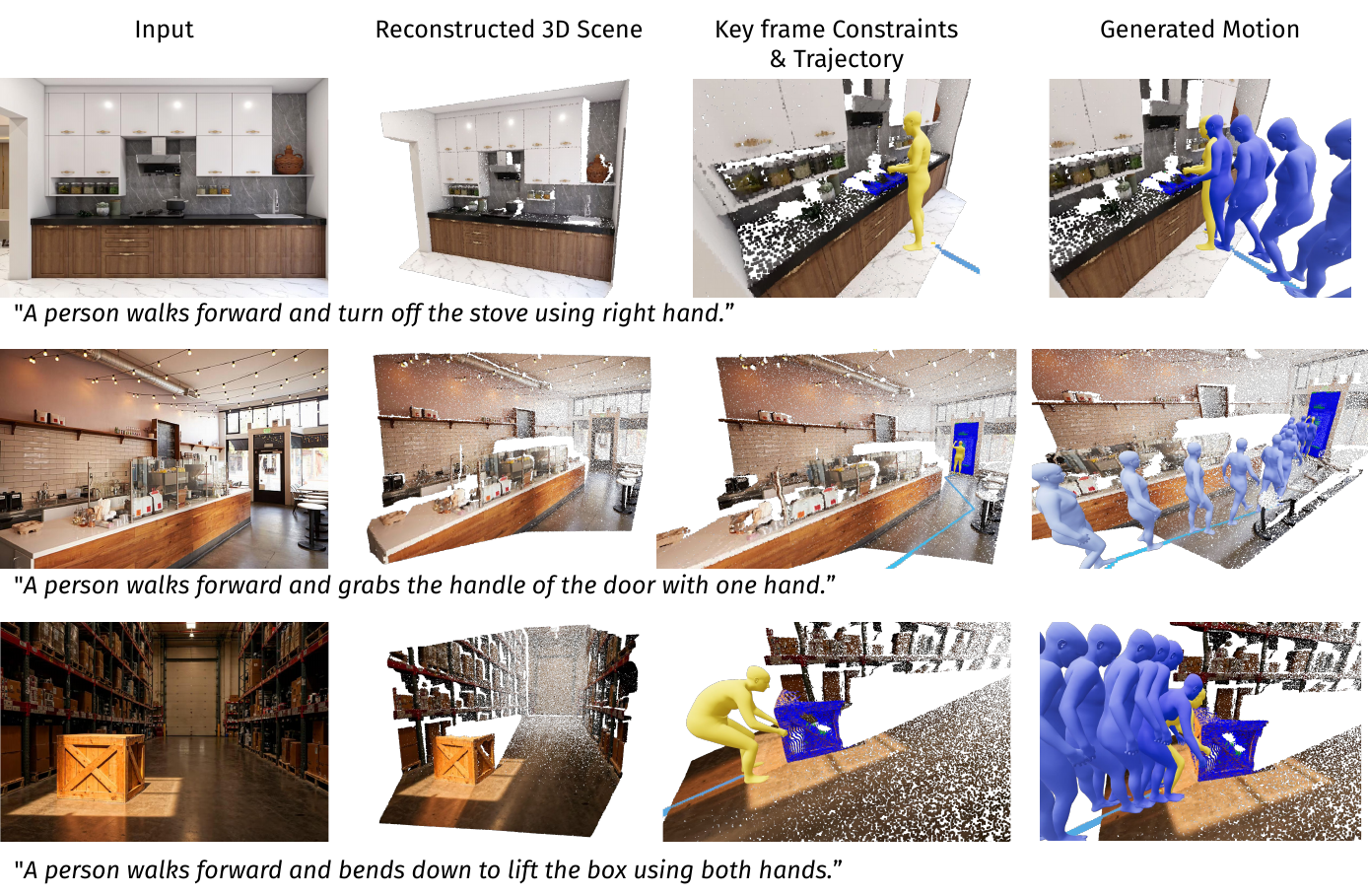}
  \caption{\textbf{In-the-wild images.} ENACT generalizes to
  uncurated phone images, producing contact-consistent motions
  despite noisy monocular reconstruction.}
  \label{fig:qualitative_in_the_wild}
\end{figure}

\noindent\textbf{Metrics.}\label{sec:exp_metrics}\
We report four physical-plausibility metrics on interaction frames
only {\rev (walk frames are excluded for every method to match the
ZeroHSI protocol, which evaluates only the interaction phase; on the
walk frames, ENACT's full SMPL-X body is collision-free in $98.23\%$
of frames with $FS{=}0.046$ across all $13$ scenes)}. A body vertex is
counted as penetrating when its KD-tree nearest scene point is within
$5$\,cm and the vertex-to-surface direction dotted with the local PCA
normal ($K{=}30$, {\rev oriented away from the scene centroid}) falls below $-0.1$.
$Pene_{\%scene}\!\downarrow$ (\%) is the {\rev percentage of penetrating
body vertices};
$Pene_{mean}\!\downarrow$ and $Pene_{max}\!\downarrow$ (m) are the
mean and maximum penetration depth. {\rev This point-cloud test is an
approximation and does not exactly follow the ZeroHSI protocol used
for the baselines, which computes $Pene_{\%scene}$ from signed
distances and, following DIMOS~\cite{zhao2023dimos}, defines
$Pene_{mean}$ and $Pene_{max}$ as the mean and maximum over frames of
the per-frame sum of signed-distance penetration over body vertices;
this protocol requires a watertight surface. To apply it exactly, we
additionally evaluate against the scene-aligned SAM~3D mesh of the
target object, which is watertight. Unlike ZeroHSI, which evaluates
against the whole scene, this exact evaluation covers only the target
object, because ENACT has no watertight mesh of the whole scene.} Foot sliding $FS\!\downarrow$
(cm) follows NeMF~\cite{he2022nemf}: contact gates at $8$\,cm
(ankle) and $4$\,cm (toe), and $FS$ is the XZ displacement during
contact weighted by $w = 2 - 2^{h/h_{\text{thr}}}$.

\noindent\textbf{Implementation.}\label{sec:exp_impl}\
All experiments run on a single NVIDIA RTX 4090. Foundation-model
checkpoints load sequentially with offloading to fit $24$\,GB of
VRAM. Per-stage runtime is reported in Appendix~\ref{app:runtime}.

\noindent\textbf{Quantitative comparison.}\label{sec:exp_quant}\
Table~\ref{tab:quantitative_anyinteraction} reports the four metrics
on the 13-sequence subset, against the three baselines {\rev listed
above}. {\rev ENACT achieves the lowest $FS$ despite operating on
the smallest input. Under the exact protocol, ENACT achieves the
lowest $Pene_{mean}$ and $Pene_{max}$, while its $Pene_{\%scene}$
remains higher than that of every baseline. Under the point-cloud
approximation, ENACT's $Pene_{mean}$ and $Pene_{max}$ are lower
still, though not directly comparable, and its $Pene_{\%scene}$ is
considerably higher: the KD-tree
query is a coarser approximation that counts every body vertex within
$5$\,cm of any point-cloud edge as penetrating, whereas the SDF query
returns clean signed distances on a watertight surface. Per baseline: LINGO
is competitive with ENACT on $FS$ but produces the deepest
penetrations of all methods; ZeroHSI is the strongest baseline on
penetration.}

\noindent\textbf{Ablation.}\label{sec:exp_ablation}\
Table~\ref{tab:quantitative_ablation} ablates the three components
of the contact-driven optimizer (Sec.~\ref{sec:method_contact_opt})
on a 4-scene AnyInteraction subset (2 indoor, 2 outdoor), and
Fig.~\ref{fig:qualitative_ablation} shows representative failures.
We disable one component at a time: affordance snapping (replaced by
raw SAM~3D vertices), the DPoser-X prior, and the GVHMR initializer
(contact-fit then starts from the SMPL-X A-pose). Affordance snapping
has the largest single effect on penetration: removing affordance
snapping {\rev raises} $Pene_{\%scene}$ ($1.86 \to 3.90$) and increases
every depth metric. Removing DPoser-X {\rev raises $Pene_{mean}$ only slightly}
but raises $FS$ from $0.051$ to $0.092$, because Phase~2 propagates
unnatural contact poses. Removing the GVHMR initializer also {\rev raises
$Pene_{mean}$ only slightly}, but unconstrained pitch and roll produce
poses without the natural body lean, and Phase~2 amplifies the
artifact into $FS{=}0.082$. Affordance snapping is therefore the
dominant driver of penetration reduction; the GVHMR initializer and
the DPoser-X prior together drive most of the foot-sliding
improvement.

\begin{figure}[!t]
    \vspace{-3mm}
  \centering
  \includegraphics[width=0.78\linewidth]{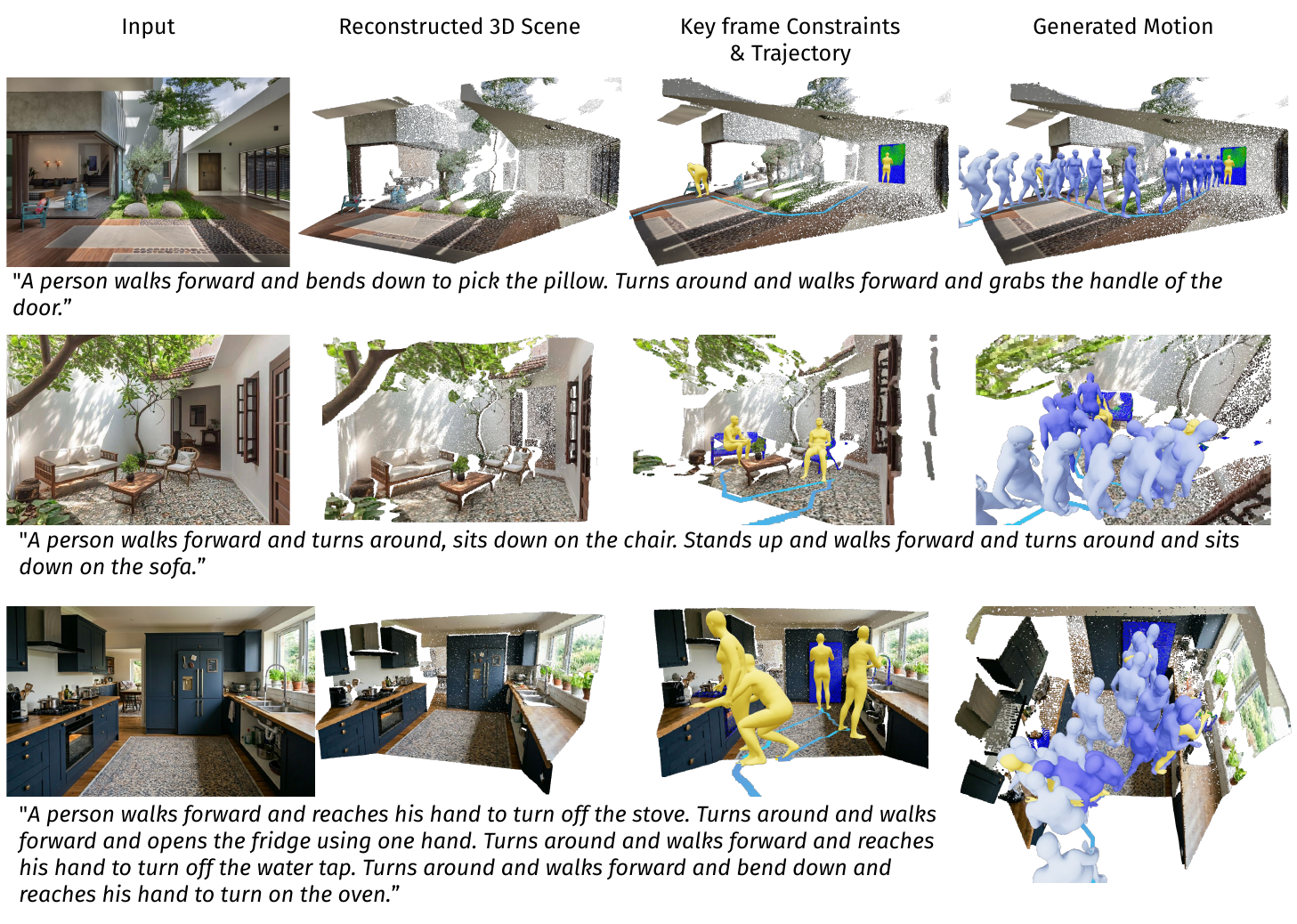}
  \caption{\textbf{Multi-step interactions.} ENACT executes a
  multi-sentence prompt as one continuous motion: each sentence
  becomes a keyframe, the planner connects successive keyframes on
  the walkable region, and Kimodo bridges interaction segments with a
  Transition phase {\rev (Phased motion generation,
  Sec.~\ref{sec:method_motion})}.}
  \label{fig:qualitative_multiinteractions}
    \vspace{-3mm}
\end{figure}

\noindent\textbf{Single-stage motion ablation.}\
Fig.~\ref{fig:qualitative_single_stage_kimodo} ablates the per-phase
motion split (Sec.~\ref{sec:method_motion}) by conditioning a single
Kimodo call on the walk trajectory and the contact pose
simultaneously. The single-stage output exhibits two systematic
artifacts: bent-over walking (left), and premature turning before
arrival (right). Per-phase conditioning is therefore necessary to
keep the walk segment free of target-pose contamination.

\noindent\textbf{Qualitative results.}\label{sec:exp_qual}\
Fig.~\ref{fig:qualitative_anyinteraction} shows ENACT outputs on
AnyInteraction (input image; MoGe cloud with planned trajectory and
contact-fitted end pose; final SMPL-X motion at uniform intervals).
The body avoids furniture along the walk and lands the correct body
part on the target object at the contact frame; side-by-side
baseline comparisons are {\rev shown in
Fig.~\ref{fig:qualitative_compare}}.
Fig.~\ref{fig:qualitative_in_the_wild} and
Appendix Fig.~\ref{fig:qualitative_trumans} show generalization to
in-the-wild phone images and to three TRUMANS
scenes~\cite{jiang2024scaling}, without per-scene tuning.
Multi-step prompts (Fig.~\ref{fig:qualitative_multiinteractions})
are handled without modification: each sentence is split on
sentence boundaries and on \mbox{``\texttt{and}''} to produce
per-phase prompts (Sec.~\ref{sec:method_motion}). Performance
degrades on state-dependent transitions, since the transition prompt does not
represent the inter-keyframe state explicitly. Empirical failure
modes (VLM JSON, Grounded-SAM masks, MoGe-2 scale, SAM~3D
reconstruction, Kimodo prompt sensitivity) are documented in
Appendix~\ref{app:failures}; structural limitations are discussed in
Sec.~\ref{sec:limitations}.

\section{Conclusion}
\label{sec:conclusion}

ENACT recasts scene-aware HSI motion synthesis from a training
problem into an orchestration problem. Every needed capability
already exists as a frozen foundation model. The missing piece was a
shared interface. A sparse VLM-authored keyframe
(Eq.~\ref{eq:keyframe}) is that interface. The keyframe is coarse
enough for a VLM to author from one image, structured enough that
each specialist receives the format that the specialist expects, and
dense enough for a constraint-conditioned {\rev diffusion model} to infill the
frames between keyframes. With no HSI-specific training and no
pre-scanned 3D scene, ENACT matches or beats baselines that consume
full 3D geometry (Sec.~\ref{sec:exp_quant}), and generalizes to
TRUMANS scenes and to in-the-wild phone images. 
The contribution is the principle, not
the system: HSI motion at the scale of casual imagery is now a
function call, not a multi-month capture campaign.

\noindent\textbf{Limitations.}\label{sec:limitations}\
ENACT inherits the failure surface of every model that ENACT
orchestrates. FLUX-Kontext fails on cluttered scenes, Grounded-SAM
mis-segments thin objects, MoGe degrades on small subjects, and
SAM~3D reconstructs specular surfaces poorly
(Appendix~\ref{app:failures}). ENACT cannot repair an upstream error
without swapping the responsible component, although ENACT inherits
any improvement to that component automatically. Structurally, ENACT
assumes static geometry: ENACT cannot model object dynamics, e.g.,
carrying, pushing, or opening drawers, and ENACT cannot model
multi-person interaction. Multi-step support extends across
keyframes only when each target object is static between contacts.
{\rev ENACT is also slow: a scene takes roughly 29~minutes
end to end, of which only about 11~minutes is computation, with the
remainder spent loading models (Appendix~\ref{app:runtime}).
In addition, ENACT cannot be evaluated exactly as ZeroHSI evaluates its
baselines: ENACT never observes the ground-truth scene mesh, and its
reconstructed point cloud is not watertight, so the exact ZeroHSI
protocol can be applied only against the SAM~3D mesh of the target
object rather than the full scene (Sec.~\ref{sec:exp_metrics}).}

\noindent\textbf{Broader impact.}\
The direct positive impact is scaling embodied-AI training data.
Billions of casual images of real environments already exist, and
ENACT turns each casual image into a candidate
\emph{(scene, motion, language)} sample, with no 3D scanning. The
direct negative impact is that ENACT lowers the cost of inserting
plausible 3D humans into real-world images, which carries risk of
non-consensual or misleading content. Mitigations include
watermarking the synthesized motion exports, gated release of any
future trained components, and reliance on the use-policy safeguards
that already ship with the foundation models that ENACT orchestrates.
ENACT releases no new pre-trained weights and no new image data; {\rev code
will be released at~\projecturl.}

\bibliographystyle{unsrt}
\bibliography{ref}

\appendix

\clearpage

\begin{center}
{\Large\bfseries Appendix}
\end{center}

\vspace{1.5em}

{\noindent\Large\bfseries Table of Contents}
\vspace{0.2em}
\hrule
\vspace{0.4em}

\noindent\textbf{A\quad Detailed Loss Derivations}\hfill\pageref{app:losses}\\
\hspace*{1.2em}A.1\quad Bidirectional Chamfer contact\dotfill\pageref{app:loss_contact}\\
\hspace*{1.2em}A.2\quad Object, scene, and floor penetration\dotfill\pageref{app:loss_pen}\\
\hspace*{1.2em}A.3\quad Foot grounding and walkable-region pull\dotfill\pageref{app:loss_foot}\\
\hspace*{1.2em}A.4\quad Tilt regularizer\dotfill\pageref{app:loss_tilt}\\
\hspace*{1.2em}A.5\quad DPoser-X score-based prior\dotfill\pageref{app:loss_prior}\\[0.25em]
\textbf{B\quad {\rev Runtime Analysis}}\hfill\pageref{app:runtime}\\[0.25em]
\textbf{C\quad Empirical Pipeline Failure Modes}\hfill\pageref{app:failures}\\[0.25em]
\textbf{D\quad VLM Input and Output}\hfill\pageref{app:vlm_input_output}\\[0.25em]
\textbf{E\quad More Qualitative Results}\hfill\pageref{app:more_qualitative_results}\\[0.25em]
{\rev\textbf{F\quad Additional Evaluation}\hfill\pageref{app:reb_eval}}\\
{\rev\hspace*{1.2em}F.1\quad Penetration against ground-truth scene geometry\dotfill\pageref{app:reb_gt_penetration}}\\
{\rev\hspace*{1.2em}F.2\quad User study\dotfill\pageref{app:reb_user_study}}\\
{\rev\hspace*{1.2em}F.3\quad Diversity analysis\dotfill\pageref{app:reb_diversity}}\\[0.25em]
{\rev\textbf{G\quad Robustness and Variance}\hfill\pageref{app:reb_robust}}\\
{\rev\hspace*{1.2em}G.1\quad Sensitivity to module failures and inconsistencies\dotfill\pageref{app:reb_sensitivity}}\\
{\rev\hspace*{1.2em}G.2\quad VLM parser consistency\dotfill\pageref{app:reb_vlm}}\\
{\rev\hspace*{1.2em}G.3\quad Robustness to image degradation\dotfill\pageref{app:reb_degradation}}\\
{\rev\hspace*{1.2em}G.4\quad End-to-end pipeline variance\dotfill\pageref{app:reb_variance}}\par

\vspace{0.4em}
\hrule
\vspace{2em}


\section{Detailed Loss Derivations}
\label{app:losses}

This appendix expands the per-term losses summarized inline in
Sec.~\ref{sec:method_contact_opt}. The eight terms and their weights
are listed in Table~\ref{tab:loss_weights} for reference; the
per-term equations follow.

\begin{table}[h]
  \centering
  \caption{\textbf{Loss terms used in the contact-driven pose
  optimizer.} Weights match the reference
  implementation; ``Active'' indicates the gating condition.}
  \label{tab:loss_weights}
  \small
  \begin{tabular}{lllc}
    \toprule
    Symbol & Term & $\lambda$ & Active \\
    \midrule
    $\mathcal{L}_{\text{cont}}$    & Bidirectional Chamfer contact            & $1.0$   & always \\
    $\mathcal{L}_{\text{obj-pen}}$ & Object penetration (signed by object normals) & $0.8$ & always \\
    $\mathcal{L}_{\text{scn-pen}}$ & Scene penetration (full cloud, PCA normals)   & $1.0$ & always \\
    $\mathcal{L}_{\text{flr-pen}}$ & Floor penetration (signed dist.\ to plane)    & $1.0$ & always \\
    $\mathcal{L}_{\text{ft-grnd}}$ & Foot grounding to floor plane                  & $1.0$ & $b^{i}_{\text{feet}}{=}1$ \\
    $\mathcal{L}_{\text{ft-walk}}$ & Foot pull to walkable region in XZ             & $0.5$ & $b^{i}_{\text{feet}}{=}1$ and $W$ exists \\
    $\mathcal{L}_{\text{tilt}}$    & Pitch/roll regularizer to GVHMR                & $2.0$ & always \\
    $\mathcal{L}_{\text{prior}}$   & DPoser-X diffusion prior on $\psi$~\cite{lu2025dposerx} & $0.1$ & {\rev always (removed only in ablation)} \\
    \bottomrule
  \end{tabular}
\end{table}

Notation follows the main paper: $V_{\text{smplx}}$ denotes the
$10\,475$ SMPL-X mesh vertices, $V_h$ the body-segment contact
vertices selected by $\text{body}_i$, $P^{\text{obj}}_{\text{moge}}$
the lifted MoGe target-object cloud, and $P_{\text{moge}}$ the full
scene cloud. The world frame has the floor at $y=0$ with normal
$\mathbf{n}$ (so the world-aligned plane reduces to
$\mathbf{n} = +\hat{\mathbf{y}}$, $d = 0$); the form below is written
for a general $(\mathbf{n}, d)$ because the optimizer stores the
original RANSAC parameters.

\subsection{Bidirectional Chamfer contact}
\label{app:loss_contact}
Let $\tilde{a}_o$ be the snapped affordance map of Eq.~\ref{eq:snap}
and let $P^{\text{cont}}_o = \{p \in P^{\text{obj}}_{\text{moge}}: \tilde{a}_o(p) \ge \tau_a\}$
be the subset of object points whose snapped score exceeds the contact
threshold{\rev~$\tau_a{=}0.5$}. The bidirectional Chamfer contact loss is
\begin{equation}
\mathcal{L}_{\text{cont}} \;=\;
\frac{1}{|V_h|}\sum_{v \in V_h}\min_{p \in P^{\text{cont}}_o}\!\|v - p\|
\;+\;
\frac{1}{|P^{\text{cont}}_o|}\sum_{p \in P^{\text{cont}}_o}\min_{v \in V_h}\!\|v - p\|.
\label{eq:contact}
\end{equation}
The first term pulls every contact-marked human vertex onto the
target surface; the second pulls every contact-marked surface point
toward the body. Both sums are needed: omitting the second leaves the
body free to make contact at a single near point and ignore the rest
of the affordance region.

\subsection{Object, scene, and floor penetration}
\label{app:loss_pen}
Object penetration is measured on \emph{non}-contact vertices
$N = V_{\text{smplx}} \setminus V_h$, signed by the per-point object
normal $\mathbf{n}_o$ at the nearest target-cloud point
$p^{\text{nn}}_v$:
\begin{equation}
\mathcal{L}_{\text{obj-pen}} \;=\;
\mathbb{E}_{v \in N:\, s_v < 0}\big[\|v - p^{\text{nn}}_v\|\big],
\qquad
s_v = (v - p^{\text{nn}}_v)^{\!\top}\mathbf{n}_o(p^{\text{nn}}_v).
\end{equation}
$s_v < 0$ identifies vertices on the inside-the-object side of the
surface; only those are penalized, so vertices outside the object
contribute nothing.

The scene penetration term has the same form but evaluates each
non-contact vertex against the full scene cloud $P_{\text{moge}}$ with
PCA-estimated normals $\mathbf{n}_{\text{pca}}$ over $K{=}30$
neighbors, oriented away from the scene centroid:
\begin{equation}
\mathcal{L}_{\text{scn-pen}} \;=\;
\mathbb{E}_{v \in N:\, \tilde{s}_v < 0}\big[\|v - \tilde{p}^{\text{nn}}_v\|\big],
\qquad
\tilde{s}_v = (v - \tilde{p}^{\text{nn}}_v)^{\!\top}\mathbf{n}_{\text{pca}}(\tilde{p}^{\text{nn}}_v).
\end{equation}
$\mathcal{L}_{\text{obj-pen}}$ and $\mathcal{L}_{\text{scn-pen}}$ are
active simultaneously: the body must avoid clipping through walls and
neighboring furniture while reaching the target.

Floor penetration uses the signed distance to the world-aligned plane,
penalizing only vertices on the below-floor side:
\begin{equation}
\mathcal{L}_{\text{flr-pen}} \;=\;
\mathbb{E}_{v:\, \mathbf{n}^{\!\top}\!v + d {\rev <} 0}\!
\big[\,{\rev -(}\mathbf{n}^{\!\top}\!v + d{\rev )}\,\big].
\label{eq:floorpen}
\end{equation}
This is exact for tilted floors, unlike a scalar
\texttt{floor\_height} comparison.

\subsection{Foot grounding and walkable-region pull}
\label{app:loss_foot}
Both terms are gated by $b^{i}_{\text{feet}}{=}1$. With $F$ the SMPL-X
foot vertex mask:
\begin{equation}
\mathcal{L}_{\text{ft-grnd}} \;=\;
\mathbb{E}_{v \in F}\big|\mathbf{n}^{\!\top}\!v + d\big|,
\qquad
\mathcal{L}_{\text{ft-walk}} \;=\;
\frac{1}{|F|}\sum_{v \in F}\min_{w \in W}\|v_{xz} - w_{xz}\|.
\end{equation}
$\mathcal{L}_{\text{ft-grnd}}$ pulls feet onto the floor plane via a
two-sided signed distance: both above-floor and below-floor feet are
penalized, since both are unphysical for a grounded pose.
$\mathcal{L}_{\text{ft-walk}}$ pulls the XZ projection of each foot
vertex toward the nearest walkable cell of $W$. The walkable term is
what prevents feet from landing on top of furniture even when the body
is upright and otherwise plausible.

\subsection{Tilt regularizer}
\label{app:loss_tilt}
The keyframe yaw is scene-aligned (Sec.~\ref{sec:method_gvhmr}), but
pitch and roll should remain close to GVHMR's image-consistent
estimate. Let $R(\theta)$ be the global rotation matrix under the
optimized $\theta$ and $R_{\text{init}}$ its GVHMR initialization. The
residual $R_\Delta = R_{\text{init}}^{\!\top} R(\theta)$ should be a
pure yaw rotation if pitch and roll are unchanged; deviations show up
as off-diagonal entries that couple yaw with pitch and roll. The
regularizer is
\begin{equation}
\mathcal{L}_{\text{tilt}} \;=\; R_\Delta[1,0]^2 + R_\Delta[1,2]^2 +
R_\Delta[0,1]^2 + R_\Delta[2,1]^2,
\end{equation}
i.e., the squared off-diagonals of the rows and columns indexed by
the $y$ axis. The regularizer decouples the yaw axis, which the
contact and walkable losses are free to adjust, from the natural body
lean, so the optimizer can re-orient the person without flattening
the original posture.

\subsection{DPoser-X score-based prior}
\label{app:loss_prior}
$\mathcal{L}_{\text{prior}}$ uses DPoser-X~\cite{lu2025dposerx}, a
diffusion model trained as a prior over plausible whole-body SMPL-X
poses. At each optimizer iteration a noise level
$t \sim \mathcal{U}(t_{\min}, t_{\max})$ is sampled{\rev, with
$t_{\min}{=}0.08$ and $t_{\max}{=}0.12$}, the body pose
$\psi$ is corrupted with Gaussian noise of the corresponding variance,
and the prior loss is the squared score norm
\begin{equation}
\mathcal{L}_{\text{prior}} \;=\;
\big\|\nabla_{\!\psi}\!\log p_t(\psi)\big\|^2,
\end{equation}
estimated by the trained DPoser-X score network. The gradient pulls
$\psi$ toward higher-density regions of the pose distribution. DPoser-X
is used purely as a prior here, not for keypoint fitting; its
contribution is isolated by the {\rev \emph{w/o} DPoser-X prior} ablation in
Sec.~\ref{sec:exp_ablation}.

\section{\texorpdfstring{{\rev Runtime Analysis}}{Runtime Analysis}}
\label{app:runtime}

Table~\ref{tab:runtime} reports the per-stage wall-clock runtime of
ENACT on a single NVIDIA RTX 4090 with model offloading and staged
execution, measured on the $n{=}4$ AnyInteraction subset used for the
ablation in Sec.~\ref{sec:exp_ablation}. The full pipeline takes
roughly 29~minutes per scene on consumer-grade hardware; {\rev the dominant
stages are FLUX-Kontext, InteractVLM, Kimodo, and SAM~3D.}

\begin{table}[h]
  \centering
  \caption{\textbf{Per-stage wall-clock runtime} on a single NVIDIA RTX
  4090 with model offloading and staged execution. Median and maximum
  across the $n{=}4$ AnyInteraction subset (same set as the ablation
  in Sec.~\ref{sec:exp_ablation}). All values in seconds.}
  \label{tab:runtime}
  \small
  \begin{tabular}{lll}
    \toprule
    Stage & Median (s) & Max (s) \\
    \midrule
    VLM action parsing                  & $176.22$ & $182.16$ \\
    MoGe v1 + Grounded-SAM + lift mask  & $75.59$  & $76.14$  \\
    Metric-scale estimation (MoGe-2)    & $16.08$  & $16.25$  \\
    SAM~3D (per object)                 & $238.25$ & $241.01$ \\
    Floor + walkable region             & $4.64$   & $13.78$  \\
    Scene-to-world alignment            & $0.26$   & $1.79$   \\
    FLUX-Kontext (per keyframe)         & $275.19$ & $286.01$ \\
    GVHMR (per keyframe)                & $152.76$ & $155.17$ \\
    InteractVLM (per keyframe)          & $435.16$ & $489.69$ \\
    Contact fitting (per keyframe)      & $71.43$  & $91.88$  \\
    Trajectory planning (per keyframe)  & $1.13$   & $2.29$   \\
    Kimodo walk + interaction {\rev (per keyframe)} & $340.53$ & $572.22$ \\
    \midrule
    \textbf{Total per scene}            & $\mathbf{1744.5}$ & $\mathbf{2088.5}$ \\
    \bottomrule
  \end{tabular}
\end{table}

\begingroup\rev
\noindent\textbf{Computation vs.\ model loading.}\label{app:reb_runtime_split}\
The per-stage times in Table~\ref{tab:runtime} are wall-clock and
include model loading. On a single 24\,GB RTX 4090 the orchestrated
foundation models cannot reside in GPU memory simultaneously, so each
stage loads its checkpoint and moves weights between CPU and GPU
memory. The actual computation accounts for approximately
$11$~minutes per scene; the remainder of the end-to-end runtime is
loading and memory-transfer overhead, which would shrink substantially
on hardware that keeps all models resident.
\par\endgroup

\section{Empirical Pipeline Failure Modes}
\label{app:failures}

A foundation-model pipeline inherits the failure surface of every model
it orchestrates. {\rev Six} empirical patterns were observed during the
13-sequence AnyInteraction evaluation; the structural counterparts
(static-scene assumption, no in-flight object manipulation) are
discussed in Sec.~\ref{sec:limitations}.

\noindent\textbf{VLM parsing.}\ The local Qwen3-VL-8B occasionally
emits malformed JSON for unusually long or syntactically nested
sentences. The parser falls back automatically to alternative API
providers (Claude / GPT-4o) without manual intervention, so the
end-to-end pipeline does not stall.

\noindent\textbf{Grounded-SAM.}\ Mask quality on small or partially
occluded objects (chair legs, drawer pulls, thin shelving) directly
bounds the lifted MoGe object cloud, which in turn bounds the contact
loss of Eq.~\ref{eq:contact}: an incomplete object cloud has no
surface for the body to make contact with, and the optimizer falls
back to scene-cloud surrounding.

\noindent\textbf{MoGe-2 metric scale.}\ The scale factor
$s = \mathrm{median}(z_{v2}/z_{v1})$ is robust but not always faithful:
when the two clouds disagree systematically (very close-up framing,
strong specularities, atypical camera intrinsics), the median ratio
shifts and the absolute scale of every downstream metric term shifts
with it.

\noindent\textbf{SAM~3D reconstruction.}\ Thin, transparent, or
articulated objects (intricate chair backrests, glass surfaces,
bicycles, multi-segment fixtures) reconstruct poorly. When the SAM~3D
mesh poorly matches the visible MoGe surface, the rasterization-based
alignment of Sec.~\ref{sec:method_sam3d} cannot recover a clean scale,
and affordance snapping (Eq.~\ref{eq:snap}) transfers scores to the
wrong MoGe points.

\noindent\textbf{Kimodo prompt sensitivity.}\ Interaction-phase motion
can vary noticeably with the phrasing of the user's per-sentence input
$s_i$ that conditions Kimodo (\S\ref{sec:method_motion}). Variance
{\rev across seeds} is non-trivial; this is the largest
non-determinism in the pipeline beyond FLUX-Kontext sampling.

\noindent\textbf{Single-image input.}\ Geometry that is not visible to
the camera does not exist in the MoGe reconstruction. If the target
object is partially behind another object, the contact placement uses
only the visible front surface, which can produce poses that visually
satisfy contact but are physically unsupported on the occluded side.

\section{VLM Input and Output}
\label{app:vlm_input_output}

\subsection{VLM Action Parsing Prompt}

The following prompt is used in Stage 1 to extract structured interaction keyframes from a natural language description and scene image. The prompt is sent to the VLM along with the input scene image. Variables in angle brackets (e.g., `<N>`) are filled at runtime.

System Prompt

You are a motion planning expert for a human-object interaction system.

**Task.** Given a scene image and a high-level description of what a person will do, generate exactly *N* keyframes , one per sentence in the input. Each keyframe describes the interaction pose of that sentence: the moment the person physically contacts the target object for that step. The walk trajectory between keyframes is handled by a separate path planner , the VLM does not describe walking keyframes. The person's starting position is the camera viewpoint (bottom-center of the image).

**Input.** The prompt includes *N* numbered sentences, each describing one interaction. The VLM must produce exactly *N* keyframes in matching order. A scene image is provided for spatial reasoning.

**Per-Keyframe Fields.** For each sentence, the VLM identifies:

1. **target\_object** , the exact object name visible in the scene (e.g., "yellow cup", "black sofa").\\

2. **body\_part** , the human body part making contact (e.g., gluteus, back, thighs, L\_Hand, R\_Hand, feet, L\_Leg, R\_Leg).\\

3. **verb** , the interaction verb (sit, lean, grab, reach, place, kneel, open, push, etc.).\\

4. **description** , one sentence describing the body contact and object part touched, starting with the action (e.g., "Person sitting on the seat of the black sofa").\\

5. **keyframe\_id** , integer (1, 2, 3, ...) matching sentence order.\\

6.**Facing Direction.** The VLM outputs exactly one of: `forward` (away from camera), `forward\_left`, `forward\_right`, `left`, `right`, or `backward` (toward camera). Rules: if sitting and facing the room, use "backward"; if interacting with a side object, use "left" or "right". The facing direction must match the interaction alignment.

7.**Flux Prompt.** For each keyframe, the VLM generates a Flux.1-Kontext image-editing prompt to insert a realistic person into the scene at the interaction pose. Rules: start with "Insert exactly one realistic full-body adult person"; describe the exact body pose at the moment of contact; describe precise placement using visible landmarks; never modify the scene; under 60 words.

8.**Feet on Ground.** A boolean field indicating whether the person has both feet on the floor at the moment of interaction. `true` for standing interactions (grab, reach, bend, lean, push, open); `false` when feet are off the ground or not load-bearing (sit, kneel, crouch, lie). This drives the foot-grounding loss in the contact fitting stage.

**Output Format.** The VLM returns only a valid JSON array with exactly *N* objects, with no explanation, no markdown, and no extra keys.

\subsection{Example Output (2 keyframes)}

[\\
  \{\\
    "keyframe\_id": 1,\\
    "verb": "grab",\\
    "body\_part": "R\_Hand",\\
    "target\_object": "purple bag",\\
    "description": "Person grabbing the handle of the purple bag with right hand",\\
    "facing\_direction": "forward",\\
    "feet\_on\_ground": true,\\
    "flux\_prompt": "Insert exactly one realistic full-body adult person standing and reaching forward with right hand to grab the handle of the purple bag on the floor, fully visible head to toe, natural pose, do not modify the scene",\\
  \},\\
  \{\\
    "keyframe\_id": 2,\\
    "verb": "grab",\\
    "body\_part": "R\_Hand",\\
    "target\_object": "fridge",\\
    "description": "Person grabbing the handle of the fridge with right hand",\\
    "facing\_direction": "forward\_right",\\
    "feet\_on\_ground": true,\\
    "flux\_prompt": "Insert exactly one realistic full-body adult person standing and reaching forward with right hand to grab the handle of the silver fridge, fully visible head to toe, natural standing pose, do not modify the scene",\\
  \}\\
]\\

\section{More Qualitative Results}
\label{app:more_qualitative_results}

\begin{figure}[h]
  \centering
  \includegraphics[width=\linewidth]{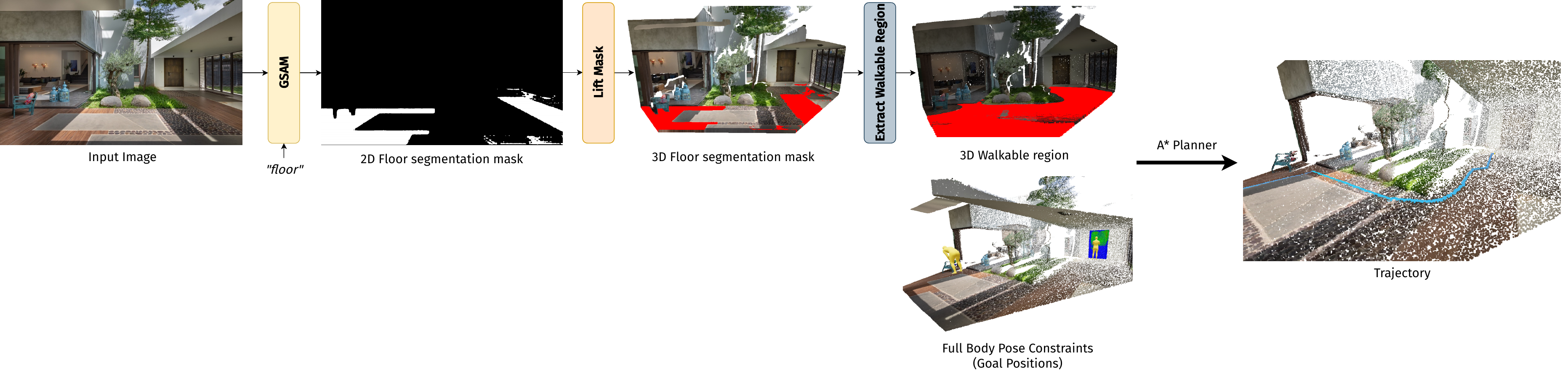}
  \caption{\textbf{Floor recovery and trajectory planning.}
  Grounded-SAM segments the floor in the input image. Lifting the 2D
  mask through MoGe's point map yields a 3D floor cloud. The walkable
  region is extracted by {\rev treating scene points
  $0.1$--$0.6\,\mathrm{m}$ above the fitted plane as obstacles} and pruning any
  cell within {\rev $0.4\,\mathrm{m}$} of an obstacle. A* on the walkable
  region plans a collision-free path from the camera-projected start
  to the contact-fitted goal pose.}
  \label{fig:traj}
\end{figure}

Fig.~\ref{fig:traj} illustrates the floor recovery and trajectory
planning stages on one AnyInteraction scene, from the input image to
the final A* path on the walkable region.

\begin{figure}[h]
  \centering
  \includegraphics[width=\linewidth]{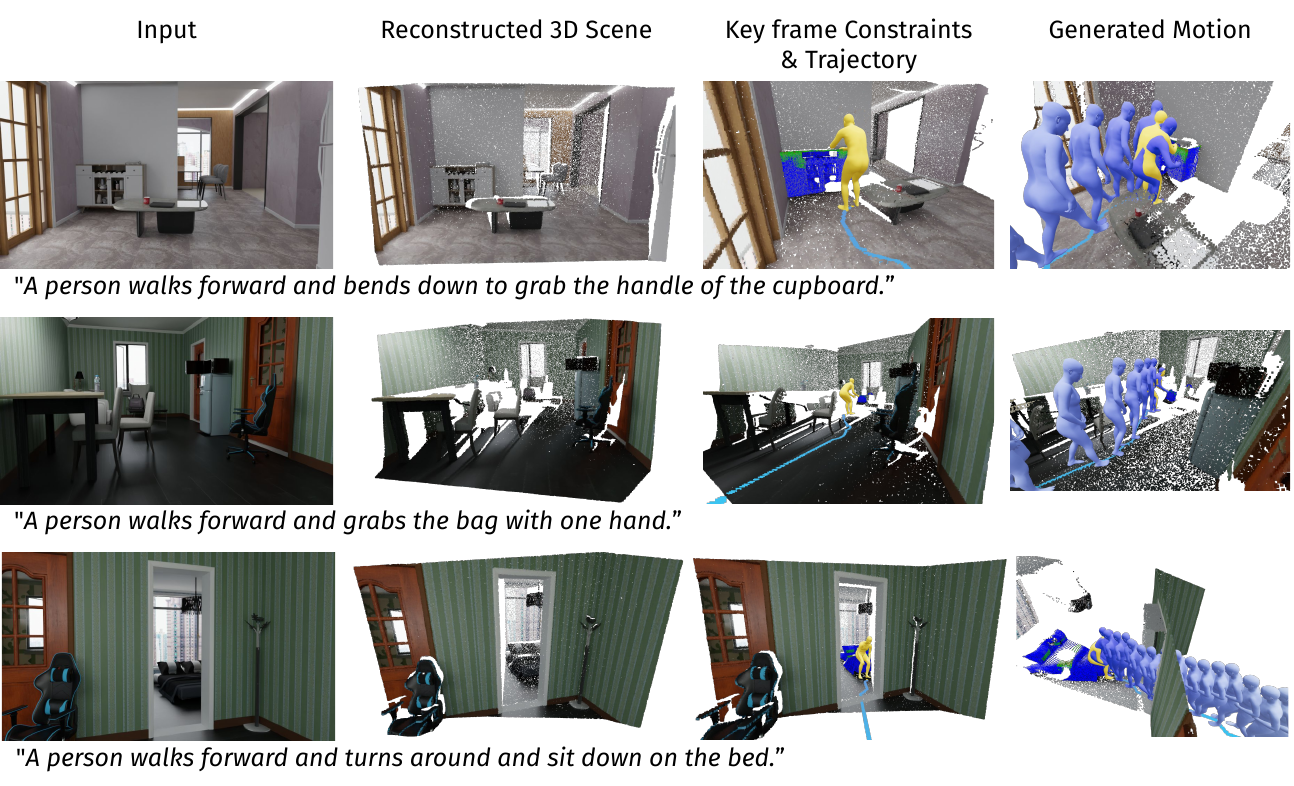}
  \caption{\textbf{TRUMANS scenes~\cite{jiang2024scaling}.} ENACT
  produces collision-aware interactions in unseen scenes from a
  single RGB image.}
  \label{fig:qualitative_trumans}
\end{figure}
\begin{figure}[h]
  \centering
  \includegraphics[width=\linewidth]{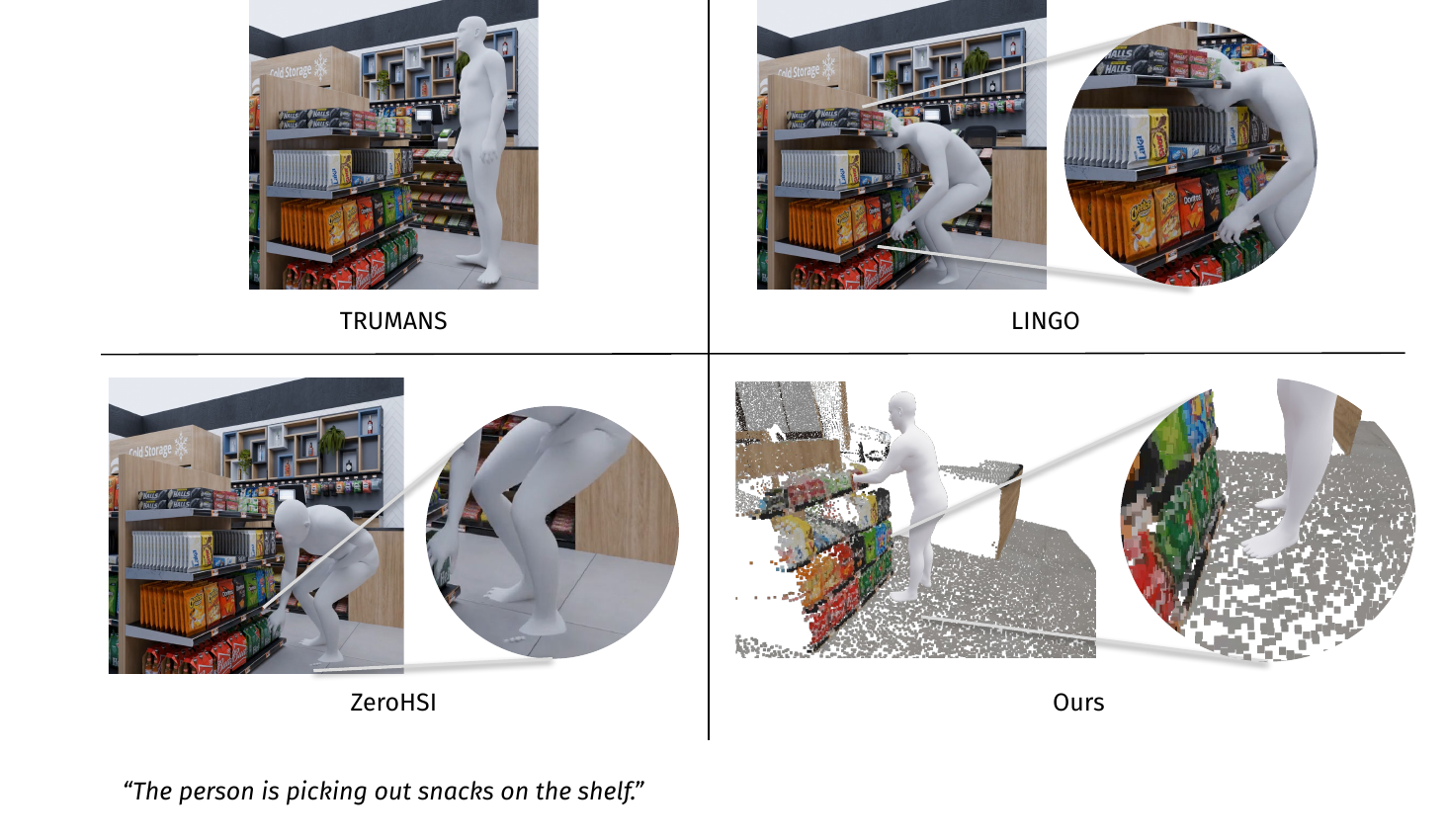}
  \caption{\textbf{Qualitative comparison on a shelf interaction scenario.}
    The figure shows the final frame of a human interaction sequence where a person reaches toward a shelf to pick up a snack item. 
    TRUMANS fails to model the intended interaction and generates a standing pose without meaningful contact with the shelf. 
    LINGO captures the bending motion required for the interaction, but produces severe body penetration artifacts with the shelf. 
    ZeroHSI generates a plausible reaching motion; however, the feet penetrate the ground plane, leading to physically implausible interaction. 
    In contrast, ENACT generates a natural reaching posture while maintaining physically consistent human-scene interactions, avoiding both object and ground penetration artifacts.}
  \label{fig:qualitative_compare}
\end{figure}

\begingroup\rev

\section{Additional Evaluation}
\label{app:reb_eval}

\subsection{Penetration Against Ground-Truth Scene Geometry}
\label{app:reb_gt_penetration}

The main comparison (Table~\ref{tab:quantitative_anyinteraction})
scores ENACT's penetration against its own MoGe reconstruction, since
ENACT never observes the ground-truth scene. To follow the ZeroHSI
protocol~\cite{li2024zerohsi} more closely, we additionally re-measure
ENACT's penetration against the ground-truth AnyInteraction scene mesh.
Because ENACT operates in the frame of its single-image reconstruction,
the MoGe point map must first be aligned to the ground-truth mesh.
This alignment is necessarily imperfect, and we report the residual
alignment error alongside the penetration values.

\begin{table}[h]
  \centering
  \rev
  \caption{\textbf{Penetration against ground-truth scene geometry} on
  AnyInteraction~\cite{li2024zerohsi} ($n{=}13$). Baseline numbers as in
  Table~\ref{tab:quantitative_anyinteraction}. ENACT has no access to
  the ground-truth scene and is aligned to it before evaluation; the
  alignment residual bounds the reliability of the GT-space values.}
  \label{tab:reb_gt_penetration}
  \small
  \begin{tabular}{lcccc}
    \toprule
    Method & $Pene_{\%scene}\!\downarrow$ & $Pene_{mean}\!\downarrow$ & $Pene_{max}\!\downarrow$ & Align.\ residual \\
    \midrule
    TRUMANS~\cite{jiang2024scaling}  & $0.046$ & $0.240$ & $1.892$ & -- \\
    LINGO~\cite{jiang2024autonomous} & $0.058$ & $0.421$ & $2.056$ & -- \\
    ZeroHSI~\cite{li2024zerohsi}     & $\mathbf{0.019}$ & $0.147$ & $1.330$ & -- \\
    ENACT (against MoGe)             & $1.880$ & $0.030$ & $0.085$ & -- \\
    ENACT (against GT mesh)          & $2.04$ & $\mathbf{0.0118}$ & $\mathbf{0.0325}$ & $0.087$ \\
    \bottomrule
  \end{tabular}
\end{table}

The alignment residual ($0.087$) is larger than both $Pene_{mean}$
($0.0118$) and $Pene_{max}$ ($0.0325$) measured against the
ground-truth mesh. Residual misalignment can shift body vertices either
inside or outside the ground-truth surface, so it can bias the measured
penetration in either direction; the GT-space values should therefore
be read together with the residual. Under both evaluation protocols
{\rev (and under the exact SAM~3D protocol of
Table~\ref{tab:quantitative_anyinteraction})}, ENACT obtains the lowest penetration depth among all methods, while
its $Pene_{\%scene}$ remains higher than that of the 3D-scene
baselines.

\subsection{User Study}
\label{app:reb_user_study}

Physical-plausibility metrics do not measure whether the generated
motion performs the instructed task. We therefore conducted a
perceptual study on $10$ sequences (single image + instruction inputs,
including multi-step chains) with $30$ valid participants from both
technical and non-technical backgrounds.
For each sequence, participants rated instruction-following,
scene-interaction plausibility, and motion naturalness on a 1--5
scale, and answered whether the person makes contact with the target
object.

\begin{table}[h]
  \centering
  \rev
  \caption{\textbf{User study} ($10$ sequences, $30$ participants).}
  \label{tab:reb_user_study}
  \small
  \begin{tabular}{lcc}
    \toprule
    Criterion & Mean score (1--5) $\uparrow$ & Rated 4 or 5 $\uparrow$ \\
    \midrule
    Instruction-following          & $4.43$ & $88\%$ \\
    Scene-interaction plausibility & $4.39$ & $88\%$ \\
    Motion naturalness             & $3.96$ & $69\%$ \\
    \midrule
    Contact with target object     & \multicolumn{2}{c}{Yes: $98.8\%$ \quad No: $1.2\%$} \\
    \bottomrule
  \end{tabular}
\end{table}

Participants judged that ENACT follows the instruction ($4.43$/5) and
interacts with the scene plausibly ($4.39$/5), and in $98.8\%$ of
responses the person reached and touched the correct object. As no
prior method addresses the single-image setting, the study is not
comparative; absolute scores should be read as a measure of task
fidelity rather than a ranking.

\subsection{Diversity Analysis}
\label{app:reb_diversity}

\noindent\textbf{Metric.}\ We measure diversity with the average
pairwise distance (APD) of body poses in a root-relative frame: global
orientation and root translation are removed, so APD reflects body
articulation rather than placement in the scene. For each scene, APD
is the mean per-joint Euclidean distance over the $22$ SMPL-X body
joints, averaged over all pairs of samples of that scene, and then
averaged across scenes. No Procrustes alignment is applied, since
zeroing global orientation and translation already places all poses in
a common canonical frame. For phase-level analysis, APD is averaged
frame by frame over each phase.

\noindent\textbf{Interaction-pose diversity.}\ We generate the same
interaction $5$ times per scene on all $13$ scenes, varying only the
FLUX-Kontext seed ($65$ generations). All upstream stages, including
the A* path, are held fixed, so the measured variation comes solely
from the interaction pose.

\begin{table}[h]
  \centering
  \rev
  \caption{\textbf{Interaction-pose diversity} across FLUX-Kontext
  seeds ($13$ scenes $\times$ $5$ seeds), measured on the initialized
  interaction pose.}
  \label{tab:reb_diversity}
  \small
  \begin{tabular}{cccc}
    \toprule
    Valid generations & Failures & APD (mm) & Mode collapse \\
    \midrule
    $65/65$ & $0.0\%$ & $96.9$ & none \\
    \bottomrule
  \end{tabular}
\end{table}

\noindent\textbf{Interaction vs.\ walking phase.}\ On the repeated
full-pipeline runs ($5$ runs on the $4$ ablation scenes), we measure
the interaction phase in the body frame (relative to the pelvis) and
the walking phase in world coordinates.

\begin{table}[h]
  \centering
  \rev
  \caption{\textbf{Phase-level APD} over repeated full-pipeline runs
  ($4$ scenes $\times$ $5$ runs).}
  \label{tab:reb_phase_apd}
  \small
  \begin{tabular}{lc}
    \toprule
    Phase & APD (mm) \\
    \midrule
    Interaction phase (pelvis-relative) & $57.8$ \\
    Walking trajectory (world)          & $448.4$ \\
    \bottomrule
  \end{tabular}
\end{table}

Walking-phase diversity is scene-dependent: it is as low as
$0.45$\,mm when there is a single natural approach to the target and
reaches about $1000$\,mm when several approaches are valid. The
interaction-phase spread after contact optimization ($57.8$\,mm) is
smaller than at initialization ($96.9$\,mm), because all samples are
fitted to the same contact constraints on the target object; this
spread is close to the error level of 3D pose estimators, and
indicates that the optimizer converges to consistent, physically valid
contacts rather than to substantially different interaction poses.
All runs completed without fallbacks.

\section{Robustness and Variance}
\label{app:reb_robust}

\subsection{Sensitivity to Module Failures and Inconsistencies}
\label{app:reb_sensitivity}

Because ENACT orchestrates several frozen models, errors in any stage
could propagate downstream. We stress each module in isolation, one
stage at a time, and measure the effect on the final output
(Table~\ref{tab:reb_sensitivity}). Detailed results for the VLM
parser, image degradation, and repeated runs follow in
Appendices~\ref{app:reb_vlm}--\ref{app:reb_variance}.

\begin{table}[h]
  \centering
  \rev
  \caption{\textbf{Per-module stress test.} Each stage is perturbed in
  isolation; $85$ runs in total.}
  \label{tab:reb_sensitivity}
  \small
  \begin{tabular}{p{0.2\linewidth}p{0.33\linewidth}p{0.37\linewidth}}
    \toprule
    Module & Perturbation & Observation \\
    \midrule
    VLM parser & $5$ meaning-preserving paraphrases per instruction ($65$ parses) & Keyframe count $100\%$, orientation $98.5\%$, verb and body part ${>}92\%$ consistent (Appendix~\ref{app:reb_vlm}). \\
    Monocular reconstruction & $5$ corruptions $\times$ $5$ severities on $13$ scenes & Shape error ${<}1.7\%$ even at the strongest corruption (Appendix~\ref{app:reb_degradation}). \\
    Pose initialization (GVHMR) & Gaussian joint noise up to ${\sim}20^\circ$ per joint & With DPoser-X, $Pene_{mean}$ stays in $0.021$--$0.024$. \\
    Image generation (FLUX-Kontext) & $5$ seeds per scene ($65$ generations) & No failures and no mode collapse (Appendix~\ref{app:reb_diversity}). \\
    Full pipeline & $5$ repeated runs on $4$ scenes ($20$ runs) & Low variance; baseline ranking preserved (Appendix~\ref{app:reb_variance}). \\
    \midrule
    All stages & $85$ runs in total & A-pose fallback triggered in $0\%$ of runs. \\
    \bottomrule
  \end{tabular}
\end{table}

The robustness follows from the structure of the contact-driven
optimizer (Sec.~\ref{sec:method_contact_opt}), which checks every
upstream prediction against the observed MoGe geometry. Predicted
contacts are first snapped to the nearest measured points
(Eq.~\ref{eq:snap}), and the body is then fitted to those contacts
under the DPoser-X prior. The GVHMR pose, the FLUX-Kontext image it
was estimated from, and the InteractVLM contacts are thus corrected
against the real geometry rather than used directly. Segmentation only
determines which object the contacts belong to: small mask errors have
limited effect because contacts are pulled onto the measured cloud,
and SAM~3D's shape prior still yields a plausible object when the mask
is slightly off.

\subsection{VLM Parser Consistency}
\label{app:reb_vlm}

For each of the $13$ scenes we write $5$ paraphrases of the
instruction (synonym substitution and rephrasing), giving $65$
instructions. Consistency is measured as majority agreement: for each
parsed field we take the most common value across the $5$ paraphrases,
count how many of the $5$ match it, and average over scenes.

\begin{table}[h]
  \centering
  \rev
  \caption{\textbf{VLM parser consistency} across $5$ paraphrases per
  instruction ($13$ scenes, $65$ parses).}
  \label{tab:reb_vlm}
  \small
  \begin{tabular}{lc}
    \toprule
    Parsed field & Consistency (\%) $\uparrow$ \\
    \midrule
    Keyframe count & $100.0$ \\
    Orientation    & $98.5$ \\
    Body part      & $95.4$ \\
    Verb           & $92.3$ \\
    Target object  & $89.2$ \\
    \bottomrule
  \end{tabular}
\end{table}

The remaining disagreements are lexical rather than semantic: the verb
or target object is occasionally named with an interchangeable word (a
synonym for the same action, or another name for the same object).
This does not change the intended interaction, and Grounded-SAM
localizes the same object downstream in either case.

\subsection{Robustness to Image Degradation}
\label{app:reb_degradation}

We corrupt the input image with $5$ degradation types (downscaling,
JPEG compression, blur, low light, and motion blur), each at
$5$ severity levels, on all $13$ scenes, and measure the change in the
reconstructed metric point cloud used for grounding. The shape error
stays below $1.7\%$ even at the strongest corruption, so the geometry
used for contact fitting and planning remains reliable on degraded
inputs.

\subsection{End-to-End Pipeline Variance}
\label{app:reb_variance}

We repeat the full pipeline $5$ times on the $4$-scene AnyInteraction
subset used for the ablation (Sec.~\ref{sec:exp_ablation}), for $20$
runs in total.

\begin{table}[h]
  \centering
  \rev
  \caption{\textbf{Run-to-run variation} (standard deviation over
  $5$ runs on $4$ scenes).}
  \label{tab:reb_variance}
  \small
  \begin{tabular}{lc}
    \toprule
    Metric & Std.\ across runs \\
    \midrule
    $Pene_{mean}$   & $\pm 0.0039$ \\
    $Pene_{max}$    & $\pm 0.0104$ \\
    $Pene_{\%scene}$ & $\pm 0.79$ \\
    $FS$            & $\pm 0.018$ \\
    \bottomrule
  \end{tabular}
\end{table}

All $20$ runs completed without triggering the fallback. The variation
is small relative to the gaps between ENACT and the baselines in
Table~\ref{tab:quantitative_anyinteraction}, and the ranking is
unchanged across runs.
\par\endgroup




\end{document}